\documentclass[11pt,a4paper]{article}
\usepackage[utf8]{inputenc}
\usepackage[T1]{fontenc}
\usepackage{lmodern}
\usepackage[margin=2.2cm]{geometry}
\usepackage{amsmath,amssymb,bm}
\usepackage{graphicx}
\usepackage{needspace}
\usepackage{longtable,booktabs,array,calc}
\usepackage[labelformat=empty,font=small,justification=justified,singlelinecheck=false]{caption}
\usepackage{authblk}
\usepackage[hidelinks]{hyperref}
\usepackage{xurl}

\providecommand{\real}[1]{#1}
\renewcommand{\boldsymbol}[1]{\bm{#1}}
\DeclareUnicodeCharacter{00B0}{\ensuremath{^\circ}}
\DeclareUnicodeCharacter{00B1}{\ensuremath{\pm}}
\DeclareUnicodeCharacter{00B2}{\textsuperscript{2}}
\DeclareUnicodeCharacter{00B7}{\ensuremath{\cdot}}
\DeclareUnicodeCharacter{00D7}{\ensuremath{\times}}
\DeclareUnicodeCharacter{0394}{\ensuremath{\Delta}}
\DeclareUnicodeCharacter{03B2}{\ensuremath{\beta}}
\DeclareUnicodeCharacter{03B4}{\ensuremath{\delta}}
\DeclareUnicodeCharacter{03B7}{\ensuremath{\eta}}
\DeclareUnicodeCharacter{03B8}{\ensuremath{\theta}}
\DeclareUnicodeCharacter{03BA}{\ensuremath{\kappa}}
\DeclareUnicodeCharacter{03BB}{\ensuremath{\lambda}}
\DeclareUnicodeCharacter{03BE}{\ensuremath{\xi}}
\DeclareUnicodeCharacter{03C1}{\ensuremath{\rho}}
\DeclareUnicodeCharacter{03C4}{\ensuremath{\tau}}
\DeclareUnicodeCharacter{1D43}{\textsuperscript{a}}
\DeclareUnicodeCharacter{1D47}{\textsuperscript{b}}
\DeclareUnicodeCharacter{2009}{\,}
\DeclareUnicodeCharacter{2032}{\ensuremath{'}}
\DeclareUnicodeCharacter{2074}{\textsuperscript{4}}
\DeclareUnicodeCharacter{2075}{\textsuperscript{5}}
\DeclareUnicodeCharacter{2076}{\textsuperscript{6}}
\DeclareUnicodeCharacter{207B}{\textsuperscript{\ensuremath{-}}}
\DeclareUnicodeCharacter{2080}{\ensuremath{_0}}
\DeclareUnicodeCharacter{2081}{\ensuremath{_1}}
\DeclareUnicodeCharacter{2082}{\ensuremath{_2}}
\DeclareUnicodeCharacter{2113}{\ensuremath{\ell}}
\DeclareUnicodeCharacter{211D}{\ensuremath{\mathbb{R}}}
\DeclareUnicodeCharacter{2192}{\ensuremath{\rightarrow}}
\DeclareUnicodeCharacter{2208}{\ensuremath{\in}}
\DeclareUnicodeCharacter{2212}{\ensuremath{-}}
\DeclareUnicodeCharacter{2264}{\ensuremath{\le}}
\DeclareUnicodeCharacter{2265}{\ensuremath{\ge}}

\title{Cardio4D: a motion-aware 4D foundation model for cine cardiac MRI}
\author[1]{Abdul Qayyum\thanks{Corresponding author: \href{mailto:a.qayyum@imperial.ac.uk}{a.qayyum@imperial.ac.uk}}}
\author[2]{Devran Ugurlu}
\author[3]{Moona Mazher}
\author[1,4]{Steven A. Niederer}
\affil[1]{National Heart and Lung Institute, Faculty of Medicine, Imperial College London, London, United Kingdom}
\affil[2]{Turing Research and Innovation Cluster: Digital Twins, The Alan Turing Institute, London, United Kingdom}
\affil[3]{Hawkes Institute, Department of Computer Science, University College London, London, United Kingdom}
\affil[4]{Division of Cardiovascular Medicine, Stanford Cardiovascular Institute, Stanford University, CA, USA}
\date{}

\begin{document}
\maketitle

\begin{abstract}
Cine cardiac MRI encodes cardiac function as motion, yet existing CMR foundation models either discard time or change data, architecture and objective together, so the contribution of motion to pretrained representations is unknown. We introduce Cardio4D, a 4D vision transformer that tokenises the full short-axis stack into space--time tubelets (5 frames × 1 slice × 16 × 16 pixels), alternates spatial attention with 3D rotary position encoding in millimetres and temporal attention with a cyclic cardiac-phase encoding in every block, and is pretrained by DINO--iBOT self-distillation with KoLeo regularisation on 100,439 UK Biobank cine scans from 95,509 participants. In a controlled design, five encoders share backbone, data, objective and fine-tuning protocol and differ only in their access to the cardiac cycle: joint space--time attention (Cardio4D-S, 28.7\,M parameters; Cardio4D-B, 114.2\,M), late temporal fusion (Late-ViT-S), single frames (3D-ViT-S) or no pretraining (Cardio4D-S (scratch)). On three external datasets (MMCMR, eight centres, 1.5--5.0\,T; M\&Ms-1, four vendors; ACDC), with paired bootstrap tests and Holm correction, Cardio4D-S improved disease classification over 3D-ViT-S on MMCMR (macro AUC 0.796 vs 0.757; difference 0.039, 95\% CI 0.015--0.064, Holm P = 0.0036) and on M\&Ms-1 with 20--40\% of the labels (up to +0.125), including when optimisation steps were matched. The identical encoder pretrained without motion lost this gain ($-$0.031 AUC on MMCMR, Holm P = 0.011), so the effect is attributable to motion rather than to the temporal layers. In regression, motion-aware encoders reduced the LVEF mean absolute error on M\&Ms-1 from 12.6 to 8.0 percentage points, restored agreement on guideline EF categories (linear-weighted κ 0.64--0.72 vs 0.05) and cut the over-estimation of reduced EF (≤ 40\%) from 32.0 to 10.2 points; ACDC showed no difference. Motion-aware 4D pretraining is therefore most valuable where labels are scarce and ventricular function is abnormal. Code will be released, and pretrained encoder weights will follow after return to UK Biobank.
\end{abstract}

\section*{Introduction}

Cine cardiac MRI records the heart through the whole cardiac cycle, and most of its clinical value lies in motion: ejection fraction, wall thickening and dyssynchrony are all changes over time {[}1{]}. Yet labelled cine data are scarce, expensive to annotate {[}2{]} and spread over many vendors and field strengths {[}3{]}, which makes self-supervised pretraining on large unlabelled cohorts such as the UK Biobank {[}4{]} attractive {[}5--7{]}.

Motion carries much of this information. In echocardiography, a video-based model estimated ejection fraction with a mean absolute error of 4.1\% and varied no more than human experts on repeated measurements {[}8{]}, and foundation models trained on one to twelve million echocardiogram videos now support broad automated interpretation {[}9--11{]}. In computer vision, video transformers learn space and time together, with attention divided between the two {[}12{]} or over joint space--time tokens {[}13{]}, and masked video pretraining learns transferable representations from unlabelled clips {[}14{]}.

Recent cardiac foundation models have shown that such pretraining works. CineMA pretrained a masked autoencoder on 74,916 cine studies and approached or exceeded task-specific networks on eight external datasets {[}15{]}. Jacob et al. trained a ViT-S/8 with DINO on 36 million CMR images from 27,524 subjects {[}16{]}. Others learned from radiology reports {[}17{]}, reconstructed whole-heart 3D+T representations from sparse 2D views {[}18{]} or aligned images with tabular patient data (ViTa) {[}19{]}. These models differ in data, architecture, objective and evaluation at once, so they cannot tell how much of their performance comes from modelling motion.

Here we isolate that question. We pretrained encoders that share one backbone, one objective, one dataset of 100,439 UK Biobank scans and one fine-tuning protocol, and differ only in what they see of the cardiac cycle: the full 3D stack over time with divided space--time attention (Cardio4D-S, Cardio4D-B), frames fused only at the end (Late-ViT-S), or single frames (3D-ViT-S), with an untrained twin as reference (Cardio4D-S (scratch)). We evaluated all of them on disease classification in three external datasets {[}3,20,21{]} spanning eight centres, four vendors and field strengths from 1.5 to 5.0 T, and on regression of ventricular function.

Our contributions are:

\begin{enumerate}
\def\labelenumi{\arabic{enumi}.}
\item
  Cardio4D, a 4D vision transformer for cine CMR that tokenises the whole short-axis stack into space--time tubelets (5 frames × 1 slice × 16 × 16 pixels), alternates spatial and temporal attention in every block, and encodes position with rotary embeddings in millimetres for space and a cyclic cardiac-phase embedding for time. It is pretrained by DINO--iBOT self-distillation with KoLeo regularisation on 100,439 UK Biobank scans from 95,509 participants, at two sizes (28.7 M and 114.2 M parameters).
\item
  A controlled comparison showing that motion-aware pretraining improves disease classification on the multi-centre MMCMR cohort (macro AUC +0.039, Holm P = 0.0036) and, with scarce labels, on M\&Ms-1 (up to +0.125 with 40\% of the labels), independent of training budget, from five encoders that share backbone, data, objective and fine-tuning protocol and differ only in how they see the cardiac cycle (joint space--time, late fusion, single frame, no pretraining), with a pre-specified primary comparison tested by paired bootstrap with Holm correction on three external datasets. A no-motion control with the identical architecture loses the gain (−0.031 AUC on MMCMR, Holm P = 0.011), so it comes from motion, not from the temporal layers.
\item
  Evidence that the benefit concentrates where it matters clinically: single-frame and untrained models over-estimate reduced EF by more than 30 points (on M\&Ms-1 at EF ≤ 40\%, 32.0 points for 3D-ViT-S against 10.2 for Cardio4D-S) and cannot separate guideline EF categories, whereas motion-aware models can.
\item
  An open benchmark protocol for cardiac foundation models: fixed splits for MMCMR (5-fold, 428 patients), M\&Ms-1 and ACDC, classification and LVEF/volume regression tasks, label-fraction and steps-matched settings, and a model registry from which one script recomputes every reported number and statistic from stored predictions (code at \url{https://github.com/RespectKnowledge/4DCardioFM}; encoder weights after return to UK Biobank).
\end{enumerate}

\section*{Results}

\subsection*{Five encoders that differ only in how they see time}

We pretrained four encoders with the same self-distillation objective {[}5,6{]}, which we previously used to pretrain a whole-heart CT and MRI segmentation model {[}22{]}, on 100,439 cine short-axis scans of 95,509 UK Biobank participants, and trained a fifth with no pretraining (Fig. 1, Table 1). All five share the backbone design, training data and fine-tuning protocol, and differ only in how they see time: Cardio4D-S and its larger version Cardio4D-B attend over the 3D stack and all frames inside every block, Late-ViT-S lets frames interact only after its last spatial block, 3D-ViT-S never sees time in pretraining, and Cardio4D-S (scratch) is not pretrained. The primary comparison, fixed before analysis, is Cardio4D-S against 3D-ViT-S; the other models show where time should enter, whether pretraining matters, and whether size helps. Every encoder was fine-tuned with the same splits on three external datasets: MMCMR (from MMCMR-427K; 428 patients, 8 centres, 1.5--5.0 T), M\&Ms-1 (four vendors, 105 test patients) and ACDC (50 test patients).

\begin{figure}[!htbp]
\centering
\includegraphics[width=\linewidth,height=0.80\textheight,keepaspectratio]{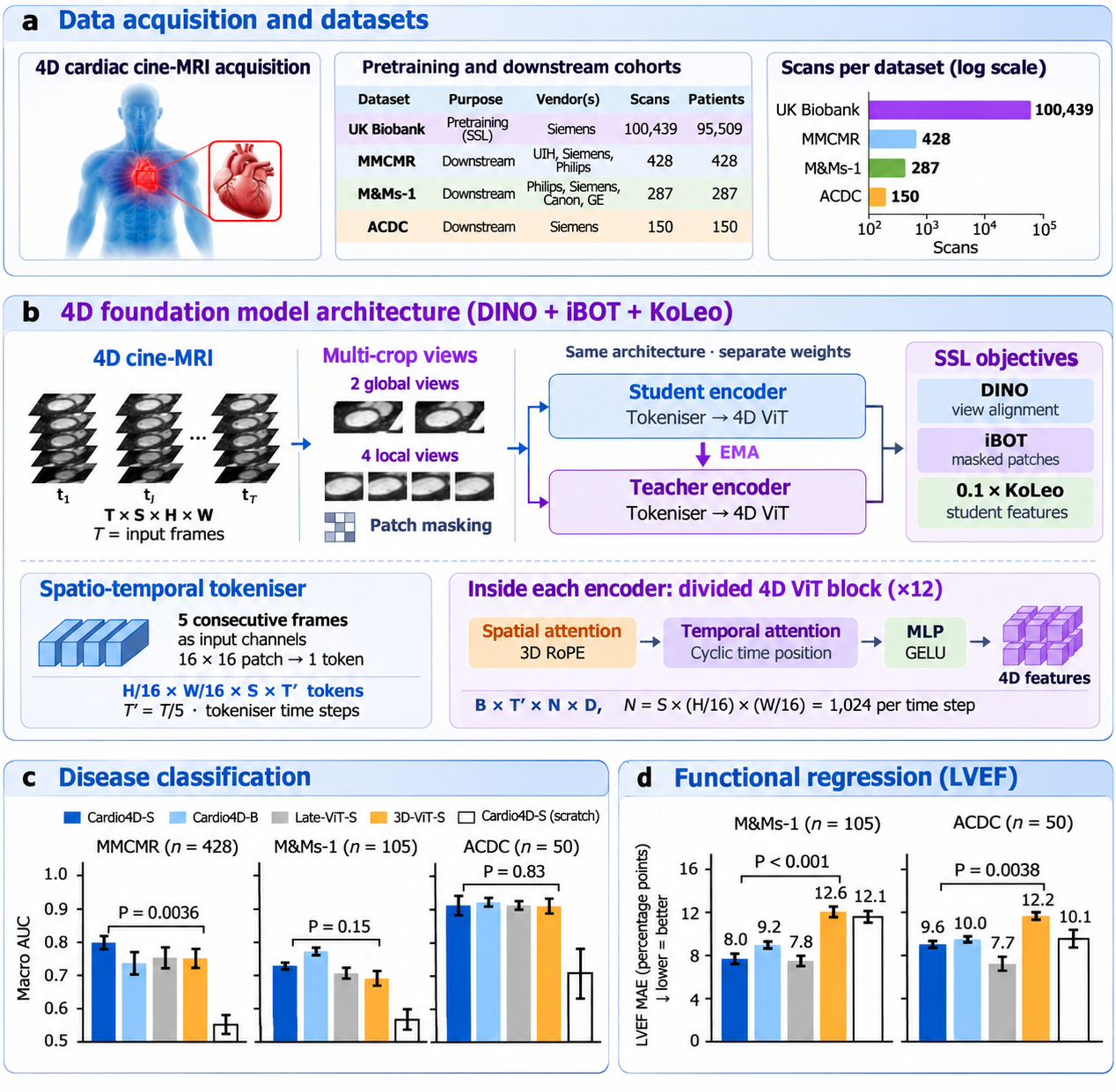}
\caption*{\textbf{Fig. 1 \textbar{} Study design and overview of Cardio4D.}
\textbf{a,} Cardiac cine-MRI acquisition, pretraining and downstream cohorts, and scans per dataset (log scale).
\textbf{b,} Architecture and self-supervised pretraining: the 4D cine input comprises $S$ short-axis slices over $T$ cardiac frames. The student receives two global and four local views, with patch masking applied to global views, whereas the exponential-moving-average (EMA) teacher receives unmasked global views only. Both use a spatio-temporal tokeniser and a divided 4D ViT encoder with spatial attention (3D RoPE), temporal attention (cyclic cardiac-phase encoding) and an MLP. Global and local views contain 1,024 and 256 spatial tokens per temporal step, respectively, for 16 input slices. Pretraining combines DINO, iBOT and KoLeo (weight 0.1).
\textbf{c,} Disease classification (macro AUC): MMCMR (out-of-fold, $n=428$, error bars, 95\% bootstrap CI); M\&Ms-1 ($n=105$) and ACDC ($n=50$), mean $\pm$ s.d. over three seeds.
\textbf{d,} Left ventricular ejection fraction (LVEF) regression, mean absolute error (MAE) in percentage points, mean $\pm$ s.d. over three seeds.
$P$ values compare Cardio4D-S with 3D-ViT-S using two-sided paired bootstrap tests (10,000 resamples), with Holm correction within each task family (Tables 2 and 3, Fig. 4).}
\end{figure}

\Needspace{0.45\textheight}

\noindent
\textbf{Table 1 \textbar{} Datasets.}
Role of each dataset, number of patients, centres and scanners,
frames per cardiac cycle (native $\rightarrow$ used by our encoders),
labels and evaluation. MMCMR vendor and field-strength counts are
per patient. CV, cross-validation; NOR, normal; DCM, dilated
cardiomyopathy; HCM, hypertrophic cardiomyopathy; HHD, hypertensive
heart disease; ARV, abnormal right ventricle; MINF, previous
myocardial infarction; HF, heart failure; HVD, heart valve disease.

\medskip

\begingroup
\small
\setlength{\tabcolsep}{3pt}
\renewcommand{\arraystretch}{1.6}
\setlength{\aboverulesep}{3pt}
\setlength{\belowrulesep}{3pt}

\noindent
\begin{tabular}{@{}
  >{\raggedright\arraybackslash}p{0.10\dimexpr\linewidth-36pt\relax}
  >{\raggedright\arraybackslash}p{0.12\dimexpr\linewidth-36pt\relax}
  >{\raggedright\arraybackslash}p{0.13\dimexpr\linewidth-36pt\relax}
  >{\raggedright\arraybackslash}p{0.23\dimexpr\linewidth-36pt\relax}
  >{\raggedright\arraybackslash}p{0.10\dimexpr\linewidth-36pt\relax}
  >{\raggedright\arraybackslash}p{0.17\dimexpr\linewidth-36pt\relax}
  >{\raggedright\arraybackslash}p{0.15\dimexpr\linewidth-36pt\relax}
@{}}

\toprule
Dataset &
Role &
Patients &
Centres / vendors &
Frames (native $\rightarrow$ used) &
Labels &
Evaluation \\
\midrule

UK Biobank &
SSL pretraining only &
95,509 (100,439 scans) &
Multi-site, single protocol; Siemens, 1.5 T &
$50 \rightarrow 50$ &
None &
--- \\

\addlinespace[5pt]

MMCMR &
Fine-tuning + test &
428 &
8 centres; UIH 264, Siemens 154, Philips 10;
1.5 T 193, 3.0 T 201, 5.0 T 34 &
$12 \rightarrow 25$ &
5 multi-label (normal, HCM, DCM, HF, HVD) &
5-fold CV, out-of-fold macro AUC \\

\addlinespace[5pt]

M\&Ms-1 &
Fine-tuning + test &
Train 150, validation 32, test 105 &
5 centres; Philips 125, Siemens 95, Canon 39, GE 28 &
25 (median) $\rightarrow$ 50 &
5 classes (NOR, DCM, HCM, HHD, ARV) &
Fixed test set, 3 seeds \\

\addlinespace[5pt]

ACDC &
Fine-tuning + test &
Train 80, validation 20, test 50 &
Single centre; Siemens, 1.5 T and 3 T &
30 (median) $\rightarrow$ 25 &
5 classes (NOR, DCM, HCM, MINF, ARV) &
Fixed test set, 3 seeds \\

\bottomrule
\end{tabular}
\endgroup

\subsection*{Seeing motion improves disease classification on the multi-centre cohorts}

Cardio4D-S reached a macro AUC of 0.796 (95\% CI 0.769--0.821) on MMCMR, 0.039 higher than 3D-ViT-S (95\% CI 0.015--0.064; Holm P = 0.0036; Table 2, Fig. 2a). On M\&Ms-1 the difference was +0.051 (−0.005 to 0.108; Holm P = 0.149), and on ACDC +0.007 (−0.043 to 0.062; P = 0.83). Cardio4D-B reached the highest M\&Ms-1 AUC (0.782 ± 0.015) and MCC (0.438 ± 0.032) but not on MMCMR (0.749, 0.007 below 3D-ViT-S; P = 0.55), so a larger encoder did not help consistently. Pretraining itself mattered most: every pretrained encoder beat Cardio4D-S (scratch), and Cardio4D-S exceeded it by 0.254 on MMCMR, 0.203 on M\&Ms-1 and 0.158 on ACDC (all adjusted P ≤ 0.006; Fig. 2b). Per class, Cardio4D-S had a higher AUC than 3D-ViT-S in 12 of 15 classes, including all five MMCMR labels, although no single class reached significance after Benjamini--Hochberg correction (smallest q = 0.31; Supplementary Fig. 4).

\begin{figure}[!htbp]
\centering
\includegraphics[width=\linewidth,height=0.72\textheight,keepaspectratio]{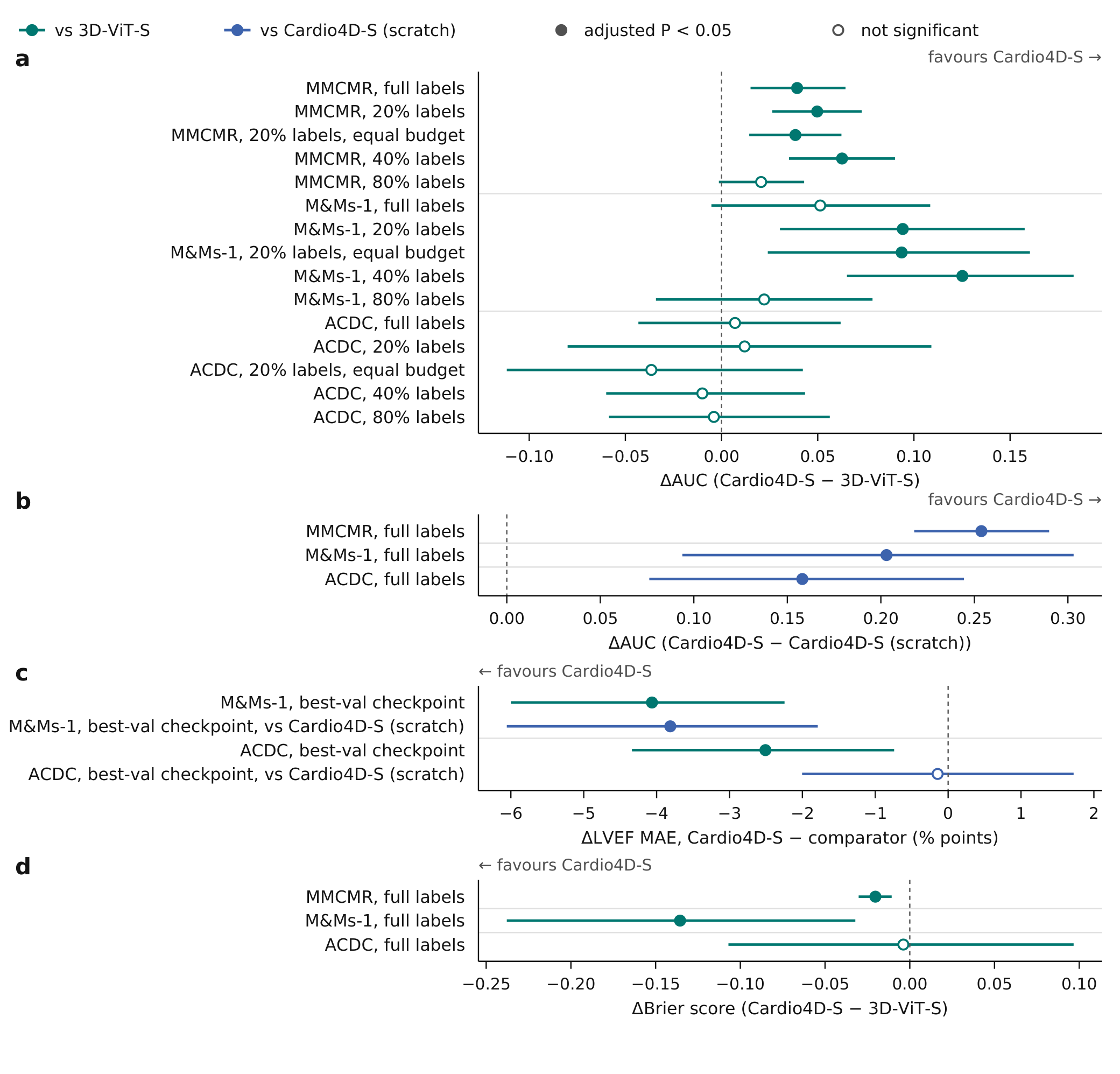}
\caption*{\textbf{Fig. 2 \textbar{} Motion-aware pretraining against single-frame} \textbf{and untrained encoders.} Differences of Cardio4D-S minus comparator with 95\% paired-bootstrap CIs over test patients (classification: n = 428 MMCMR, 105 M\&Ms-1 and 50 ACDC) (10,000 resamples). a, Disease-classification AUC vs 3D-ViT-S at full and reduced label fractions, including the equal-training-budget check. b, AUC vs Cardio4D-S (scratch). c, LVEF MAE (best-validation checkpoint). d, Brier score (exploratory). Filled markers, two-sided adjusted P \textless{} 0.05 (Holm within each family; Brier unadjusted).}
\end{figure}

\Needspace{0.35\textheight}

\noindent
\textbf{Table 2 \textbar{} Disease classification on three external datasets.}
All encoders share one backbone, the same UK Biobank
pretraining data and the same fine-tuning protocol.
Bold, best value in each column.

\medskip

\begingroup
\small
\setlength{\tabcolsep}{3pt}
\renewcommand{\arraystretch}{1.6}

\begin{center}
\resizebox{\linewidth}{!}{%
\begin{tabular}{@{}lccccc@{}}
\toprule
Encoder &
\shortstack{MMCMR\\AUC (95\% CI)$^{a}$} &
\shortstack{M\&Ms-1\\AUC$^{b}$} &
\shortstack{M\&Ms-1\\MCC$^{b}$} &
\shortstack{ACDC\\AUC$^{b}$} &
\shortstack{ACDC\\MCC$^{b}$} \\
\midrule

Cardio4D-S
& \textbf{0.796} (0.769--0.821)$^{*}$
& $0.737 \pm 0.009$
& $0.321 \pm 0.015$
& $0.930 \pm 0.034$
& $0.608 \pm 0.071$ \\

Cardio4D-B
& 0.749 (0.719--0.778)
& $\mathbf{0.782} \pm 0.015$
& $\mathbf{0.438} \pm 0.032$
& $\mathbf{0.939} \pm 0.017$
& $0.640 \pm 0.021$ \\

Late-ViT-S
& 0.764 (0.735--0.791)
& $0.719 \pm 0.011$
& $0.344 \pm 0.023$
& $0.938 \pm 0.004$
& $0.640 \pm 0.053$ \\

3D-ViT-S
& 0.757 (0.728--0.784)
& $0.708 \pm 0.019$
& $0.256 \pm 0.087$
& $0.925 \pm 0.028$
& $\mathbf{0.647} \pm 0.078$ \\

Cardio4D-S (scratch)
& 0.542 (0.509--0.575)
& $0.559 \pm 0.018$
& $0.088 \pm 0.054$
& $0.721 \pm 0.111$
& $0.204 \pm 0.162$ \\

\bottomrule
\end{tabular}%
}
\end{center}
\endgroup

ᵃ Macro AUC over five labels, out-of-fold predictions from 5-fold cross-validation (n = 428); 95\% bootstrap CI over patients (10,000 resamples). ᵇ Mean ± s.d. over three seeds of the 105 (M\&Ms-1) and 50 (ACDC) test patients; AUC is the one-vs-rest macro average. * Holm-adjusted P \textless{} 0.05 against 3D-ViT-S, the pre-specified primary comparison (paired bootstrap, two-sided; MMCMR P = 0.0036, M\&Ms-1 P = 0.149, ACDC P = 0.83). AUC, area under the ROC curve; MCC, Matthews correlation coefficient.

\subsection*{The advantage is largest when labels are scarce}

With 20\% of the training labels, Cardio4D-S exceeded 3D-ViT-S by 0.050 on MMCMR (0.026--0.073, Holm P = 0.0004) and 0.094 on M\&Ms-1 (P = 0.018); with 40\%, by 0.063 (0.035--0.090, P = 0.0004) and 0.125 (P = 0.0004; Fig. 3). At 80\% the gap closed (+0.021, P = 0.07, and +0.022, not significant). The gain at 20\% did not come from fewer optimisation steps: with the number of steps matched to the full-label run, it remained +0.038 on MMCMR (0.014--0.062, P = 0.002) and +0.094 on M\&Ms-1 (0.024--0.160, P = 0.011). ACDC showed no difference at any label fraction.

\begin{figure}[!htbp]
\centering
\includegraphics[width=\linewidth,height=0.72\textheight,keepaspectratio]{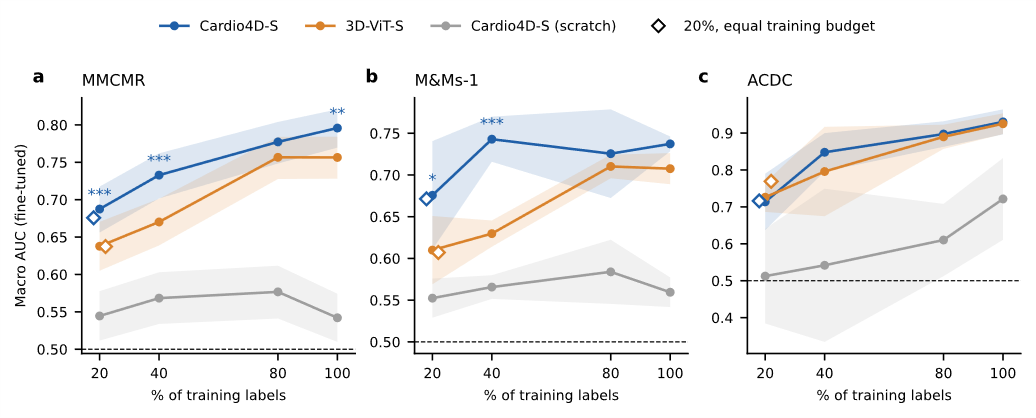}
\caption*{\textbf{Fig. 3 \textbar{} The advantage is largest when labels are scarce.} Macro AUC against the fraction of training labels (20\%, 40\%, 80\% and 100\%) for each dataset, with the 20\% run whose steps match the full-label run. MMCMR, out-of-fold AUC over 428 patients; M\&Ms-1 (n = 105) and ACDC (n = 50), mean ± s.d. over three seeds. Differences to 3D-ViT-S were tested by paired bootstrap (two-sided, 10,000 resamples), Holm-adjusted within the label-fraction family; the steps-matched run is unadjusted.}
\end{figure}

\subsection*{Seeing motion lowers ejection-fraction error, most when EF is reduced}

In LVEF regression, Cardio4D-S had an MAE of 7.98 percentage points on M\&Ms-1 (r = 0.837) against 12.56 for 3D-ViT-S (r = 0.112), a difference of −4.06 (95\% CI −6.00 to −2.24; Holm P = 0.0002; Fig. 4a,b, Table 3). On ACDC the MAE was 9.61 against 12.21 (−2.51, −4.34 to −0.74; P = 0.004). Late-ViT-S was best on both datasets (7.79 and 7.71), so the gain follows access to motion rather than one architecture. Cardio4D-S (scratch) was 3.81 points worse than Cardio4D-S on M\&Ms-1 (P = 0.0006) and similar on ACDC. The same pattern held for LV volumes and RVEF (Table 3): a motion-aware encoder had the lowest error for every target on both datasets, and on M\&Ms-1 single-frame and untrained encoders roughly doubled the LV volume error (EDV 52--53 ml against 28--31 ml); on ACDC the volume differences were smaller.

\begin{figure}[!htbp]
\centering
\includegraphics[width=\linewidth,height=0.72\textheight,keepaspectratio]{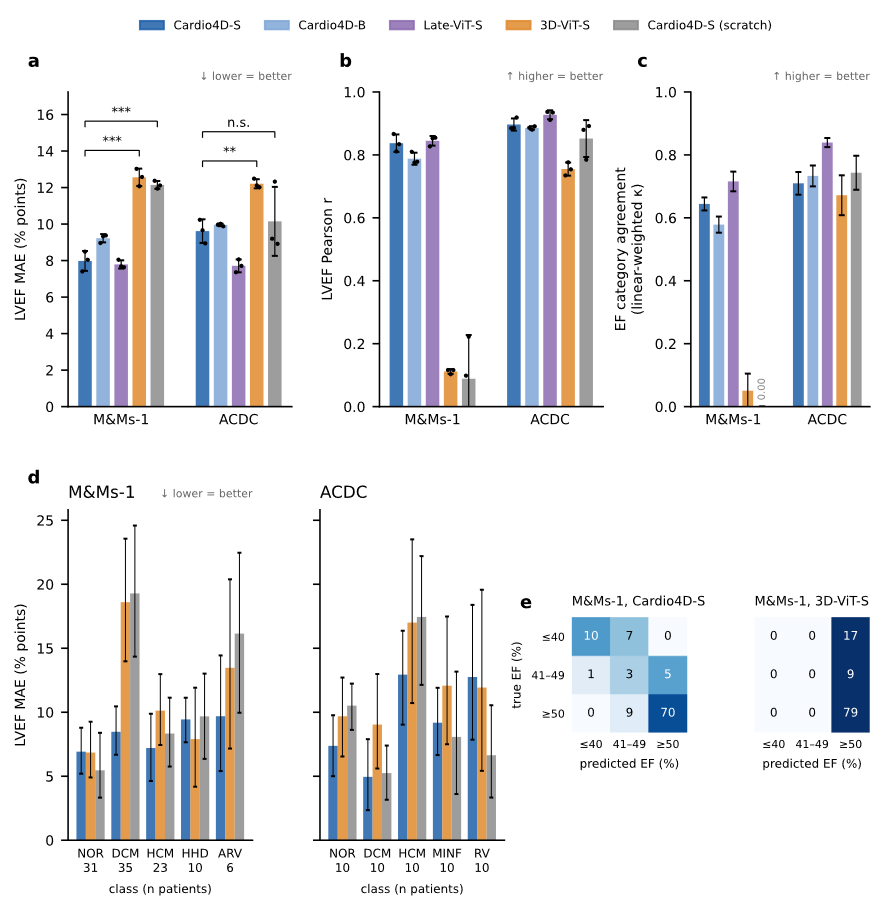}
\caption*{\textbf{Fig. 4 \textbar{} Motion-aware encoders estimate LVEF more accurately.} a, MAE; b, Pearson r; c, linear-weighted κ for guideline EF categories; d, MAE by diagnosis; e, EF-category confusion matrices. n = 105 (M\&Ms-1) and 50 (ACDC) test patients. a--c, bars, mean over three seeds; dots, individual seeds; error bars, ±1 s.d. over seeds; brackets, Cardio4D-S against 3D-ViT-S (lower) and against Cardio4D-S (scratch) (upper) by paired bootstrap over patients (two-sided, 10,000 resamples), Holm-adjusted across the two datasets (** P \textless{} 0.01, *** P \textless{} 0.001; n.s., not significant). d, MAE per diagnostic class for Cardio4D-S, 3D-ViT-S and Cardio4D-S (scratch), from seed-averaged predictions; error bars, 95\% bootstrap CI over patients; numbers under the classes, patients per class. e, counts of patients by true and predicted EF category on M\&Ms-1.}
\end{figure}

\textbf{Table 3 \textbar{} Regression of ventricular volumes and function.} Mean absolute error (MAE) on the test patients, mean ± s.d. over three seeds; lower is better. Bold, lowest MAE for each dataset and target.

\begin{longtable}[]{@{}
  >{\raggedright\arraybackslash}p{(\columnwidth - 10\tabcolsep) * \real{0.1097}}
  >{\raggedright\arraybackslash}p{(\columnwidth - 10\tabcolsep) * \real{0.2003}}
  >{\raggedright\arraybackslash}p{(\columnwidth - 10\tabcolsep) * \real{0.1715}}
  >{\raggedright\arraybackslash}p{(\columnwidth - 10\tabcolsep) * \real{0.1735}}
  >{\raggedright\arraybackslash}p{(\columnwidth - 10\tabcolsep) * \real{0.1735}}
  >{\raggedright\arraybackslash}p{(\columnwidth - 10\tabcolsep) * \real{0.1715}}@{}}
\toprule\noalign{}
\begin{minipage}[b]{\linewidth}\raggedright
Dataset
\end{minipage} & \begin{minipage}[b]{\linewidth}\raggedright
Encoder
\end{minipage} & \begin{minipage}[b]{\linewidth}\raggedright
LVEF (\%)
\end{minipage} & \begin{minipage}[b]{\linewidth}\raggedright
LV EDV (ml)
\end{minipage} & \begin{minipage}[b]{\linewidth}\raggedright
LV ESV (ml)
\end{minipage} & \begin{minipage}[b]{\linewidth}\raggedright
RVEF (\%)ᵃ
\end{minipage} \\
\midrule\noalign{}
\endhead
\bottomrule\noalign{}
\endlastfoot
M\&Ms-1 (n = 105) & Cardio4D-S & 7.98 ± 0.55* & \textbf{28.0} ± 1.0 & \textbf{24.8} ± 0.9 & \textbf{8.52} ± 0.19 \\
& Cardio4D-B & 9.22 ± 0.23 & 31.4 ± 1.1 & 29.8 ± 0.8 & 8.69 ± 0.35 \\
& Late-ViT-S & \textbf{7.79} ± 0.23 & 30.2 ± 1.6 & 25.2 ± 1.7 & 8.88 ± 0.06 \\
& 3D-ViT-S & 12.56 ± 0.48 & 53.0 ± 9.6 & 46.5 ± 6.7 & 9.86 ± 0.11 \\
& Cardio4D-S (scratch) & 12.14 ± 0.22 & 51.8 ± 8.8 & 53.4 ± 25.8 & 11.49 ± 2.77 \\
ACDC (n = 50) & Cardio4D-S & 9.61 ± 0.65* & 23.3 ± 1.7 & 23.8 ± 2.1 & 9.77 ± 0.72 \\
& Cardio4D-B & 9.95 ± 0.07 & 27.7 ± 1.0 & 26.2 ± 0.8 & 9.25 ± 0.18 \\
& Late-ViT-S & \textbf{7.71} ± 0.35 & \textbf{22.9} ± 0.9 & \textbf{19.7} ± 1.2 & \textbf{8.83} ± 0.21 \\
& 3D-ViT-S & 12.21 ± 0.25 & 26.3 ± 2.2 & 29.5 ± 5.8 & 10.04 ± 0.38 \\
& Cardio4D-S (scratch) & 10.15 ± 1.89 & 28.1 ± 5.1 & 27.2 ± 7.3 & 9.67 ± 0.53 \\
\end{longtable}

One model per dataset predicts all four targets; the checkpoint with the lowest validation LVEF MAE is used. * Holm-adjusted P \textless{} 0.05 against 3D-ViT-S for LVEF, the pre-specified primary regression comparison (paired bootstrap over patients on seed-averaged predictions, 10,000 resamples, two-sided; M\&Ms-1 P = 0.0002, ACDC P = 0.0038). ᵃ Excluding one M\&Ms-1 patient with an RV label artefact (n = 104) leaves the order unchanged (Cardio4D-S 8.18, Cardio4D-B 8.35, Late-ViT-S 8.49, 3D-ViT-S 9.49, Cardio4D-S (scratch) 11.07). EDV, end-diastolic volume; ESV, end-systolic volume; EF, ejection fraction.

The errors concentrate where EF is clinically decisive (Fig. 5). All models over-estimate low EF and under-estimate high EF, but they differ almost only in the reduced band (≤40\%). There, on M\&Ms-1, Cardio4D-S over-estimated by 10.2 points and Late-ViT-S by 13.7, against 32.0 for 3D-ViT-S and 34.5 for Cardio4D-S (scratch); above 60\%, all models under-estimated by 7--13 points. Consistently, motion-aware models separated the guideline EF categories (linear-weighted κ 0.64 for Cardio4D-S and 0.72 for Late-ViT-S), whereas 3D-ViT-S (κ 0.05) and Cardio4D-S (scratch) (κ 0.00, preserved EF predicted for every patient) did not, despite similar accuracy (0.73--0.79) driven by the majority of preserved-EF patients (Fig. 4c,e). By diagnosis, the largest LVEF gains were in dilated cardiomyopathy (M\&Ms-1 MAE 8.5 vs 18.6; ACDC 5.0 vs 9.0) and myocardial infarction (ACDC 9.2 vs 12.1), with normal hearts estimated equally well (Fig. 4d).

\begin{figure}[!htbp]
\centering
\includegraphics[width=\linewidth,height=0.72\textheight,keepaspectratio]{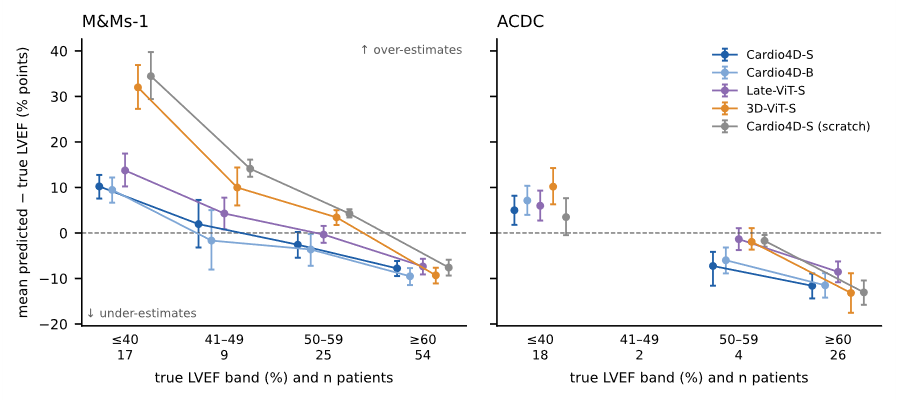}
\caption*{\textbf{Fig. 5 \textbar{} Motion-aware models track reduced ejection fraction.} Mean predicted minus true LVEF per band of true LVEF for each model, from seed-averaged predictions of the best-validation checkpoint; error bars, 95\% bootstrap CIs over patients; numbers under the bands, test patients. Bands with fewer than three patients are not shown (ACDC 41--49\%).}
\end{figure}

\subsection*{Robustness and calibration}

3D-ViT-S fitted the M\&Ms-1 training data (training loss fell to 0.11--0.13) but its validation LVEF error was lowest in the first 1--7 epochs and then rose, indicating a failure to generalise rather than to optimise. With the last-epoch checkpoint instead of the best-validation one, the M\&Ms-1 advantage of Cardio4D-S persisted (−2.80 points), whereas on ACDC it largely disappeared (−0.24), so the ACDC regression result depends on checkpoint selection with a 20-patient validation set. Cardio4D-S was also better calibrated than 3D-ViT-S: the Brier score was lower on MMCMR (by 0.020, 0.011--0.030; P = 0.0001) and by 0.136 on M\&Ms-1 (0.032--0.238; P = 0.009), with no difference on ACDC (Supplementary Fig. 5).

\subsection*{The gain comes from motion, not from the architecture}

3D-ViT-S differs from Cardio4D-S in two ways at once: it sees no motion, and it has no temporal attention layers. To tell these apart, we pretrained a control that keeps the Cardio4D-S encoder unchanged and removes only the motion. Cardio4D-S (no motion) has the same encoder as Cardio4D-S but was pretrained on still frames, so it sees no motion during pretraining. On MMCMR it reached a macro AUC of 0.765: 0.031 below Cardio4D-S (95\% CI 0.009--0.053; Holm P = 0.011) and no different from 3D-ViT-S (+0.008, −0.014 to 0.032; P = 0.47). On M\&Ms-1 its AUC was 0.698 ± 0.025, against 0.737 ± 0.009 for Cardio4D-S and 0.708 ± 0.019 for 3D-ViT-S (Cardio4D-S minus control +0.042, −0.019 to 0.104; Holm P = 0.34); on ACDC the three were similar (0.924, 0.930 and 0.925). The same encoder thus performs like the single-frame model when it is pretrained without motion. The gain did not depend on long pretraining: Cardio4D-S after 40,000 of the 78,200 steps reached 0.797 on MMCMR, 0.752 on M\&Ms-1 and 0.938 on ACDC, and Cardio4D-B after 19,550 steps reached 0.776, 0.749 and 0.948 (Supplementary Table 6). Comparisons with the control are secondary, Holm-adjusted within each dataset (Supplementary Table 6); the checkpoint comparisons are descriptive.

\subsection*{Frozen 4D embeddings encode cardiac function}

Without any fine-tuning, a linear readout of frozen Cardio4D-S embeddings correlated with LVEF at r = 0.815 across 286 M\&Ms-1 patients (ridge regression on standardised embeddings, penalty chosen from 13 values between 10⁻² and 10⁴, out-of-fold predictions from 5-fold cross-validation), 0.136 higher than from 3D-ViT-S embeddings (0.053--0.223; Holm P = 0.008; Supplementary Fig. 6), whereas on ACDC (n = 150) the difference was −0.09 (P = 0.28). For disease classification, no frozen encoder was consistently best in a linear probe (Supplementary Fig. 7): 3D-ViT-S was ahead on ACDC, and Cardio4D-S on M\&Ms-1 when the probe also saw the variation over time, so the classification gain appears when the encoder is fine-tuned. The trajectory of the embedding over the cycle, retrieval and scanner information are shown in Supplementary Fig. 14.

\section*{Discussion}

Under a design that held pretraining data, backbone, self-distillation objective and fine-tuning protocol fixed, access to cardiac motion during pretraining improved disease classification on the most heterogeneous external cohort (MMCMR macro AUC +0.039, Holm P = 0.0036) and, under label scarcity, on M\&Ms-1 (+0.094 and +0.125 with 20\% and 40\% of the labels). The same representation reduced the LVEF error on M\&Ms-1 from 12.6 to 8.0 percentage points and the over-estimation of reduced EF (≤ 40\%) from 32.0 to 10.2 points, restoring agreement on guideline EF categories (weighted κ 0.64--0.72 against 0.05). Single-frame and untrained encoders regressed towards the population mean EF, a failure mode that aggregate accuracy conceals and that only category-level agreement and band-wise bias expose.

We interpret the gain as a property of the information available to the pretext task rather than of the architecture. Function-defining phenotypes, such as systolic wall thickening, chamber emptying and regional dyssynchrony, are expressed as change between phases and are invisible in any single frame; an encoder that never observes the cycle can learn phase-invariant anatomy but not contractility, and its fine-tuned predictions collapse towards the mean. Consistent with this, masked-patch prediction was harder without temporal context (final iBOT loss 3.59 for 3D-ViT-S against 2.52--2.72 for the encoders that see time; Supplementary Fig. 2), indicating that neighbouring phases carry information that the self-distillation objective exploits. Most directly, Cardio4D-S (no motion), the identical encoder with identical temporal layers pretrained without motion, lost the classification gain (−0.031 AUC on MMCMR, Holm P = 0.011) and was indistinguishable from 3D-ViT-S, so the effect is attributable to motion in the training signal, not to added capacity.

Where temporal information enters mattered less than whether it enters. Late temporal fusion matched or exceeded joint space--time attention in regression and on ACDC, and quadrupling the encoder (Cardio4D-B, 114.2 M parameters) did not consistently improve on Cardio4D-S, suggesting that at about 10⁵ pretraining scans the limiting factor is the content of the pretraining signal rather than model capacity or fusion depth. The gain was concentrated at 20--40\% of the labels, persisted when optimisation steps were matched to the full-label run, and closed at 80\%: the regime in which a foundation model is deployed, such as a new centre or a rare phenotype with few annotated patients. Frozen embeddings showed the same asymmetry. A linear readout of Cardio4D-S predicted LVEF on M\&Ms-1 markedly better than 3D-ViT-S (r = 0.81 against 0.68), yet no frozen encoder was consistently best for disease classification, indicating that functional information is linearly accessible in the pretrained representation whereas diagnostic separability is largely realised during fine-tuning.

These results help to interpret recent cardiac MRI foundation models, which differ simultaneously in data, architecture, objective and use of time {[}15--19{]}. Encoders pretrained on individual images {[}16{]} are well placed for anatomical tasks but, on this evidence, forgo the functional information that dominates EF estimation and that echocardiographic video models exploit {[}8--11{]}. Spatiotemporal models such as 3D+T masked autoencoders {[}18{]} and ViTa {[}19{]} do see motion, but alongside other design changes; the controlled comparison here isolates the contribution of motion and provides a reference against which such models can be placed.

ACDC showed no advantage. With 50 single-centre test patients, well-separated classes (AUC above 0.92 for every pretrained encoder) and a 20-patient validation set, it offers little headroom and little statistical power, and its regression gain depended on checkpoint selection. Its errors were not uniformly in one direction either: 3D-ViT-S recognised HCM more often on ACDC (87\% against 67\%), whereas Cardio4D-S did so on M\&Ms-1 (57\% against 36\%; Supplementary Fig. 11). We report ACDC as a null result rather than an anomaly to be explained away.

Several limitations qualify these conclusions. Pretraining used a single cohort acquired with one vendor and protocol (Siemens, 1.5 T), and generalisation rests on three external datasets. Pretrained embeddings also encode acquisition site: the MMCMR centre could be decoded from frozen Cardio4D-S embeddings with a balanced accuracy of about 0.78, the highest of the encoders (Supplementary Fig. 14). Because centres differ in case mix, part of the classification signal could in principle be site-related. The gain was nonetheless consistent in direction across vendors, field strengths and most centres, and significant at 1.5 T and at the largest centre (Supplementary Fig. 12); because cross-validation mixed centres between training and test folds, leave-centre-out evaluation and site-invariant pretraining remain important next steps. MMCMR labels are database diagnoses rather than core-laboratory adjudications. Per-class differences were consistent in direction but individually underpowered (smallest q = 0.31).

Motion is the defining information of cine MRI. When every other factor is held fixed, a foundation model that is allowed to see it learns representations that classify disease more accurately with few labels and estimate ventricular function without collapsing towards normal. Cardiac MRI foundation models should therefore be pretrained on the full cardiac cycle, and the controlled benchmark released with this work provides a reference for testing how they use it.

\section*{Methods}

\subsection*{Datasets}

We used four cine CMR datasets (Table 1). UK Biobank short-axis cines {[}4{]} were used only for self-supervised pretraining. Three external datasets, none of which entered pretraining, were used for fine-tuning and testing: MMCMR {[}21{]}, a multi-centre cohort of 428 patients from eight centres scanned at 1.5, 3.0 and 5.0 T; M\&Ms-1 {[}3{]}, a benchmark from five centres and four vendors; and ACDC {[}20{]}, a single-centre benchmark. Together the test data span five vendors (UIH, Siemens, Philips, Canon and GE), field strengths from 1.5 to 5.0 T and native temporal resolutions from 12 to 30 frames per cycle.

In MMCMR, each fold has 256--258 training, 85--86 validation and 85--86 test patients; 124 patients carry more than one label and 86 carry none of the five, and these 86 count as negatives for every label. M\&Ms-1 and ACDC use the public CineMA five-class splits. UK Biobank short-axis stacks have a median of 11 slices at 1.83 mm in-plane and 10 mm slice spacing. LVEF, LV end-diastolic volume (EDV), LV end-systolic volume (ESV) and RVEF regression targets come from the expert contours of M\&Ms-1 and ACDC; MMCMR has no volumetric labels and is used for classification only.

\textbf{MMCMR preparation.} We used the fully sampled multi-coil short-axis cine k-space of MMCMR-427K {[}21{]}. Each coil image was reconstructed by an inverse two-dimensional Fourier transform and the coils were combined by root-sum-of-squares; no learned or accelerated reconstruction was used. Voxel spacing was not carried through this reconstruction, so 1.5 × 1.5 × 8.0 mm was assumed for every scan. Labels are the diagnoses released with the database (up to five per patient, 18 categories). The five targets are healthy control, hypertrophic cardiomyopathy, dilated cardiomyopathy, heart failure and heart valve disease; patients with only other diagnoses are negatives for all five. Of 700 patients with released diagnoses, 670 had a known diagnosis and 460 of these had a fully sampled short-axis cine; we removed 31 cines with fewer than six slices and one exact duplicate image, leaving 428 patients, every cine with 12 frames. Where one in-plane axis was more than 1.8 times the other, its central half was kept, removing readout oversampling. Each scan was cropped to 128 × 128 pixels around the left-ventricle centre from an nnU-Net segmentation model trained on ACDC (used only to place the crop on MMCMR) before the steps below, and its frames were resampled to 25 per cycle. Folds were assigned once by greedy multi-label stratification (5 folds, seed 0), so each fold holds about a fifth of the positives of every label.

ACDC\textquotesingle s 100 official training patients were split 80/20 into training and validation, stratified by class (seed 42), and its 50 official test patients were held out. MMCMR used stratified 5-fold cross-validation over all 428 patients; within each fold, 12.5\% of the development patients, stratified by label, formed the validation set.

\subsection*{Preprocessing and temporal resampling}

Each study is a short-axis stack of S slices over T₀ frames. Every frame sequence is resampled to a fixed T frames (UK Biobank and M\&Ms-1: 50; MMCMR and ACDC: 25) by linear interpolation over the closed cardiac cycle, so the last frame connects back to the first. For a frame sequence $x_0,\ldots,x_{T_0-1}$ and output index k (equation (1)):

\begin{equation}
\begin{aligned} \tau_k &= \frac{k\,T_0}{T},\qquad i = \lfloor \tau_k \rfloor,\qquad w = \tau_k - i,\\ \tilde{x}_k &= (1-w)\,x_{i \bmod T_0} + w\,x_{(i+1) \bmod T_0},\qquad k = 0,\dots,T-1 \end{aligned}
\end{equation}

Each volume was rescaled to {[}0, 1{]} between the 0.5th and 99.5th percentiles of its non-zero voxels and stored as 8-bit (MMCMR, already cropped around the heart during preparation, was divided by its 99.5th percentile). Images were resampled in-plane to 1.5 mm and cropped to 128 × 128 pixels (192 mm) around a heart centre found without labels from cardiac motion, then resampled through-plane to 10 mm and padded or cropped to 16 slices (160 mm); a slice mask marks padded slices. Frames were resampled cyclically to the model\textquotesingle s frame count when loaded. During pretraining each augmented view was additionally z-scored over its valid slices; fine-tuning used the {[}0, 1{]} intensities without this step, identically for every encoder.

\subsection*{Divided space--time encoder}

The 4D input $X \in \mathbb{R}^{T\times S\times H\times W}$ is cut into non-overlapping tubelets of 5 frames × 1 slice × 16 × 16 pixels (5 frames × 10 mm × 24 mm × 24 mm after resampling to 1.5 mm in-plane). A convolutional stem embeds each tubelet: its 5 frames enter as input channels and three strided convolutions (kernels 4, 2 and 2; 64, 128 and d channels, with normalisation between them) reduce 16 × 16 pixels to one d-dimensional token. Position enters through rotary encodings rather than learned embeddings: spatial attention rotates queries and keys by each token\textquotesingle s physical (z, y, x) position in millimetres, and temporal attention by its cardiac phase, encoded periodically so that the last time step neighbours the first. Each transformer block applies attention over space (all slices and in-plane positions of one time step), then over time (one location across the whole cycle), then an MLP, all pre-normalised. For token $\mathbf{z}_{s,t}$ at spatial position s and time step t in block ℓ (equations (2) and (3)):

\begin{equation}
\mathbf{z}'_{s,t} = \mathbf{z}^{(\ell-1)}_{s,t} + \mathrm{MSA}^{\mathrm{RoPE\text{-}3D}}_{\text{space}}\big(\mathrm{LN}(\mathbf{z}^{(\ell-1)}_{1:N,t})\big)_s
\end{equation}

\begin{equation}
\begin{aligned} \mathbf{z}''_{s,t} &= \mathbf{z}'_{s,t} + \mathrm{MSA}^{\mathrm{RoPE\text{-}cyc}}_{\text{time}}\big(\mathrm{LN}(\mathbf{z}'_{s,1:T'})\big)_t,\\ \mathbf{z}^{(\ell)}_{s,t} &= \mathbf{z}''_{s,t} + \mathrm{MLP}\big(\mathrm{LN}(\mathbf{z}''_{s,t})\big) \end{aligned}
\end{equation}

where T′ is the number of temporal tokens and N the number of spatial tokens. Late-ViT-S applies only spatial attention per frame and fuses time after the last block (four temporal-attention blocks after the 12 spatial blocks with cyclic phase encoding, over one summary vector per time step; these blocks start as an identity so that the model begins as a per-frame encoder; it was pretrained on 10-frame clips, the other encoders on 50). 3D-ViT-S is pretrained on single frames; at fine-tuning it encodes every frame with 1 × 16 × 16 patches and no temporal attention so frames never interact inside the encoder and are combined only by the pooling of the fine-tuning head. The block diagram is Supplementary Fig. 1.

\subsection*{Self-supervised pretraining}

All pretrained encoders use the same DINO-style self-distillation with masked-token (iBOT) and KoLeo terms. A student $g_\theta$ and a teacher $g_\xi$ receive different augmented views; the teacher is an exponential moving average of the student. For a global view, the DINO loss is the cross-entropy between the centred, sharpened teacher distribution and the student distribution over K prototypes (equation (4)):

\begin{equation}
\begin{aligned} P_t(\mathbf{x}) &= \mathrm{softmax}\!\left(\frac{g_\xi(\mathbf{x}) - \mathbf{c}}{\tau_t}\right),\qquad P_s(\mathbf{x}) = \mathrm{softmax}\!\left(\frac{g_\theta(\mathbf{x})}{\tau_s}\right),\\ \mathcal{L}_{\mathrm{DINO}} &= -\sum_{\mathbf{x}\neq\mathbf{x}'} P_t(\mathbf{x})^{\top}\log P_s(\mathbf{x}') \end{aligned}
\end{equation}

The iBOT term applies the same cross-entropy to patch tokens that are masked for the student and visible to the teacher (half of the studies in a batch are masked, each at a ratio drawn from U(0.10, 0.50), as space--time tubes sampled preferentially in moving regions), averaged over the masked set M (equation (5)):

\begin{equation}
\mathcal{L}_{\mathrm{iBOT}} = -\frac{1}{|\mathcal{M}|}\sum_{i\in\mathcal{M}} P_t(\mathbf{u}_i)^{\top}\log P_s(\hat{\mathbf{u}}_i)
\end{equation}

The KoLeo regulariser spreads the batch of normalised class embeddings $\mathbf{f}_1,\ldots,\mathbf{f}_n$; equation (6) also gives the total pretraining loss:

\begin{equation}
\begin{aligned} \mathcal{L}_{\mathrm{KoLeo}} &= -\frac{1}{n}\sum_{i=1}^{n}\log\Big(\min_{j\neq i}\lVert \mathbf{f}_i-\mathbf{f}_j\rVert_2\Big),\\ \mathcal{L} &= \mathcal{L}_{\mathrm{DINO}} + \lambda_{\mathrm{iBOT}}\,\mathcal{L}_{\mathrm{iBOT}} + \lambda_{\mathrm{KoLeo}}\,\mathcal{L}_{\mathrm{KoLeo}} \end{aligned}
\end{equation}

The teacher is updated after each step and the centre c by a running mean of teacher outputs (equation (7)):

\begin{equation}
\boldsymbol{\xi} \leftarrow m\,\boldsymbol{\xi} + (1-m)\,\boldsymbol{\theta},\qquad \mathbf{c} \leftarrow \mu\,\mathbf{c} + (1-\mu)\,\frac{1}{B}\sum_{b=1}^{B} g_\xi(\mathbf{x}_b)
\end{equation}

Pretraining ran for 78,200 steps (about 100 epochs of 782 steps) from seed 0. The Small encoders used 32 studies per GPU on one node of four NVIDIA GH200 GPUs (global batch 128); Cardio4D-B used 16 per GPU on two nodes (global batch 128). The learning rate warmed up linearly over 4,000 steps to 2.5 × 10⁻⁴ with AdamW (β₁ = 0.9, β₂ = 0.95) and then decayed along a cosine to 1\% of the peak, 2.5 × 10⁻⁶, with weight decay 0.05 and gradient clipping at 3.0. The student temperature was $\tau_s$ = 0.1; the teacher temperature $\tau_t$ rose from 0.04 to 0.07 over the first 30\% of training, and the teacher momentum m from 0.994 to 1. The loss weights were $\lambda_{\mathrm{iBOT}}$ = 1 and $\lambda_{\mathrm{KoLeo}}$ = 0.1, each head had 4,096 prototypes, and the last head layer was frozen for the first 1,000 steps. Two global views covered 75--100\% of the 192 mm field of view and were resampled to 128 × 128 pixels; four local views covered 30--50\% and were resampled to 64 × 64; every view was rotated by up to ±15°, given a random gamma transform and Gaussian noise, and z-scored over its valid slices. Supplementary Table 3 lists every setting. Training loss, its components and embedding standard deviation were logged every 100 steps (Supplementary Fig. 2) to detect collapse.

\subsection*{Encoder variants and study design}

We pretrained five encoders that share one backbone and differ only in what they see of the cardiac cycle and whether they are pretrained. All were fine-tuned and evaluated with the same splits, preprocessing and protocol on three external cine CMR datasets. The headline model was chosen before testing by a pre-registered rule: the highest mean validation score across the three datasets (Cardio4D-S 0.721 vs Cardio4D-B 0.672; Table 4).

\textbf{Table 4 \textbar{} Encoder variants.} All encoders share the backbone design, pretraining data and fine-tuning protocol; SSL, self-supervised learning.

\begin{longtable}[]{@{}
  >{\raggedright\arraybackslash}p{(\columnwidth - 6\tabcolsep) * \real{0.1458}}
  >{\raggedright\arraybackslash}p{(\columnwidth - 6\tabcolsep) * \real{0.3864}}
  >{\raggedright\arraybackslash}p{(\columnwidth - 6\tabcolsep) * \real{0.2989}}
  >{\raggedright\arraybackslash}p{(\columnwidth - 6\tabcolsep) * \real{0.1688}}@{}}
\toprule\noalign{}
\begin{minipage}[b]{\linewidth}\raggedright
Model
\end{minipage} & \begin{minipage}[b]{\linewidth}\raggedright
What it sees
\end{minipage} & \begin{minipage}[b]{\linewidth}\raggedright
Pretraining
\end{minipage} & \begin{minipage}[b]{\linewidth}\raggedright
Width / depth / heads
\end{minipage} \\
\midrule\noalign{}
\endhead
\bottomrule\noalign{}
\endlastfoot
Cardio4D-S & 3D short-axis stack × all frames, divided space--time attention & DINO-style SSL, 78,200 steps & 384 / 12 / 6 \\
Cardio4D-B & as Cardio4D-S & DINO-style SSL, 78,200 steps & 768 / 12 / 12 \\
Late-ViT-S & frames encoded separately, temporal fusion at the end & DINO-style SSL, 78,200 steps & 384 / 12 / 6 \\
3D-ViT-S & single 3D frames, no temporal context in pretraining & DINO-style SSL, 78,200 steps & 384 / 12 / 6 \\
Cardio4D-S (scratch) & as Cardio4D-S & none (random initialisation) & 384 / 12 / 6 \\
\end{longtable}

Encoder size is read from each checkpoint\textquotesingle s stored configuration, and every fine-tuning run loaded its checkpoint with no missing or unexpected parameters. 3D-ViT-S has the same blocks without temporal attention and therefore fewer parameters (21.6 M vs 28.7 M in the encoder); Late-ViT-S has 28.9 M and Cardio4D-B 114.2 M.

\subsection*{Comparison encoders}

Every comparison encoder used the same pretraining data, objective and settings as Cardio4D-S unless stated, and all were fine-tuned with the same protocol, splits and preprocessing.

\begin{itemize}
\item
  \textbf{Late-ViT-S} (28.9 M parameters): single-frame tokens; frames meet only in four cyclic temporal blocks that act on one summary vector per time step and start as the identity. Pretrained on 10-frame clips.
\item
  \textbf{3D-ViT-S} (21.6 M): the same blocks without temporal attention, pretrained on single frames.
\item
  \textbf{Cardio4D-S (scratch)} (28.7 M): the Cardio4D-S architecture from random initialisation, fine-tuned without layer-wise learning-rate decay.
\item
  \textbf{Cardio4D-S (no motion)} (28.7 M; supplementary): the Cardio4D-S encoder pretrained for 78,200 steps on clips without motion. It separates the effect of motion from that of the temporal layers.
\item
  \textbf{Cardio4D-S at 40,000 steps} (supplementary): the checkpoint after 40,000 of the 78,200 steps of the Cardio4D-S run.
\item
  \textbf{Cardio4D-B at 19,550 steps} (supplementary): a separate Cardio4D-B run trained on a 25-epoch schedule (25 × 782 steps), not a checkpoint of the main run.
\item
  \textbf{ViTa} (external reference; supplementary): a vision--tabular cardiac MRI foundation model pretrained on 3D+T short- and long-axis cine and tabular data of about 42,000 UK Biobank participants {[}19{]}; we used the short-axis image-encoder weights released in its repository (\url{https://github.com/Yundi-Zhang/ViTa}) as provided and fine-tuned it end to end with the same protocol as our encoders (learning rate 1 × 10⁻⁴, LLRD 0.75, weight decay 0.05, 150 epochs with 10 warm-up, EMA 0.998), except that its inputs were resampled to 50 frames on every dataset (MMCMR included, where our encoders used 25).
\end{itemize}

\subsection*{Fine-tuning for classification}

Each pretrained encoder was fine-tuned end to end with a linear head on the pooled token, with layer-wise learning-rate decay (LLRD): block ℓ of L uses learning rate $\eta_\ell = \eta\,\delta^{L-\ell}$, with η = 1 × 10⁻⁴ and δ = 0.75. Cardio4D-S (scratch) used the same η without LLRD. MMCMR used sigmoid outputs with binary cross-entropy per label; M\&Ms-1 and ACDC used softmax with cross-entropy; both used label smoothing of 0.1. Every run used batches of 4 studies and up to 150 epochs, with 10 warm-up epochs and AdamW with linear warm-up and cosine decay to 1 × 10⁻⁶, stepped per iteration, weight decay 0.05, gradient clipping at 1.0, stochastic depth 0.1, head dropout 0.3, bfloat16 arithmetic and an exponential moving average of the weights (decay 0.998). Training stopped after 60 epochs without improvement. Classes were neither re-weighted nor re-sampled. M\&Ms-1 inputs were resampled to 50 frames, and ACDC and MMCMR inputs to 25.

Augmentation was the same for every model: with probability 0.8, rotation by up to ±180°, scaling by ±15\% and translation by ±8\%; with probability 0.8, brightness and contrast changes of ±0.2; with probability 0.3, Gaussian noise of s.d. 0.1; and a temporal shift of up to one frame. 3D-ViT-S on MMCMR was first fine-tuned without the temporal shift by a configuration error; all 25 of its MMCMR runs (five folds at full labels, 20\%, 40\%, 80\% and the equal-budget setting) were repeated with the shift, and only the repeated runs are reported. Its out-of-fold macro AUC changed by at most 0.004. The checkpoint with the best validation score (Matthews correlation coefficient for M\&Ms-1 and ACDC, macro AUC for MMCMR) was kept and only then evaluated on the test set. Supplementary Table 5 lists every setting.

Label efficiency. Training sets were subsampled to 20\%, 40\% and 80\% of patients by class-stratified sampling (one draw, seed 0) from each fold\textquotesingle s training set; rounding within classes gave 57--60, 108--111 and 210--213 MMCMR patients per fold, 32, 63 and 123 for M\&Ms-1, and 20, 35 and 65 for ACDC, with class proportions within 0.026 of the full set, with validation and test sets unchanged. Because fewer patients also means fewer optimisation steps, a sensitivity analysis at 20\% scaled the epochs so the number of steps matched the full-label run (MMCMR: 663 epochs, 45 warm-up).

\subsection*{Fine-tuning for regression}

One model per encoder predicts LVEF, LV EDV, LV ESV and RVEF together with a linear head and mean squared error on targets standardised with the training split\textquotesingle s mean and s.d., using the same splits and test patients as classification (checked one to one). The checkpoint was chosen by validation LVEF mean absolute error (MAE). Three seeds per model and dataset gave 30 runs. As a sensitivity analysis, the last-epoch checkpoint was evaluated as well.

\subsection*{Evaluation metrics}

Classification: macro-averaged one-vs-rest AUC (primary), accuracy, balanced accuracy, macro F1 and the Matthews correlation coefficient (MCC). For MMCMR, out-of-fold predictions over the five folds are pooled before computing AUC. Regression: MAE, Pearson r and mean bias. Guideline EF categories (reduced ≤40\%, mildly reduced 41--49\%, preserved ≥50\%) are compared with linear-weighted Cohen\textquotesingle s κ over the three ordered categories (equation (8)):

\begin{equation}
\kappa_w = 1 - \frac{\sum_{i,j} w_{ij}\,O_{ij}}{\sum_{i,j} w_{ij}\,E_{ij}},\qquad w_{ij} = \frac{|i-j|}{2}
\end{equation}

where O is the observed and E the expected confusion matrix under independence. Calibration uses the Brier score and the expected calibration error with 15 equal-width bins (top-label for multiclass, averaged over labels for MMCMR) (equation (9)):

\begin{equation}
\begin{aligned} \mathrm{BS} &= \frac{1}{n}\sum_{i=1}^{n}\sum_{c=1}^{C}\big(p_{ic} - y_{ic}\big)^2,\\ \mathrm{ECE} &= \sum_{b=1}^{15}\frac{|B_b|}{n}\,\big|\mathrm{acc}(B_b) - \mathrm{conf}(B_b)\big| \end{aligned}
\end{equation}

ECE is always reported together with the Brier score, because a non-discriminative model can have a low ECE.

\subsection*{Statistical analysis}

All comparisons are paired over the same test patients, using 10,000 bootstrap resamples of patients with a fixed seed per comparison. For a difference Δ = $M_A - M_B$, the 95\% CI is the 2.5th--97.5th percentile of the resampled differences, and the two-sided P value (equation (10)) is

\begin{equation}
P = \min\!\Big(1,\; 2\,\min\big(\Pr{}^{*}(\Delta^{*}\le 0),\; \Pr{}^{*}(\Delta^{*}\ge 0)\big)\Big)
\end{equation}

where Pr* is the proportion over bootstrap resamples. Primary comparisons were fixed in advance: Cardio4D-S vs 3D-ViT-S in AUC across the three datasets, and in LVEF MAE across the two regression datasets, each family Holm-adjusted. Secondary comparisons are Holm-adjusted within their family; per-class comparisons are Benjamini--Hochberg-adjusted across the 15 classes for each model; calibration tests are exploratory and unadjusted. For M\&Ms-1 and ACDC, metrics are reported as mean ± s.d. over three seeds; the paired bootstrap uses each patient\textquotesingle s class probabilities averaged over the three seeds.

\subsection*{Software and reporting}

Models were built in Python with PyTorch and timm; analyses used NumPy, pandas, SciPy, scikit-learn and Matplotlib. The released environment file lists every package and its version.

\section*{Data, code and ethics}

\textbf{Data availability.} Access to the UK Biobank dataset requires a formal application through the UK Biobank Access Management System (\url{https://www.ukbiobank.ac.uk/register-apply/}). M\&Ms-1 and ACDC are public challenge datasets, and MMCMR-427K is publicly available under a CC BY-NC 4.0 licence at \url{https://huggingface.co/datasets/CMRxRecon/MMCMR-427K} (ref. 21); this work used the short-axis cine scans of 428 patients with the five diagnostic labels. No participant-level UK Biobank data, embeddings or predictions are released.

\textbf{Code availability.} Code for pretraining, fine-tuning, evaluation and every table and figure, with the model registry and the fixed splits, will be released at \url{https://github.com/RespectKnowledge/4DCardioFM}. Pretrained encoder weights will be released after their return to UK Biobank as derived data, following UK Biobank\textquotesingle s guidance on trained models.

\textbf{Ethics.} UK Biobank has approval from the North West Multi-centre Research Ethics Committee as a Research Tissue Bank (REC reference 21/NW/0157; previously 11/NW/0382 and 16/NW/0274), which covers research using its data, and all participants gave written informed consent. The downstream datasets are de-identified and were used under their data-use terms.

\section*{References}

\begin{enumerate}
\def\labelenumi{\arabic{enumi}.}
\item
  McDonagh, T. A. et al. 2021 ESC Guidelines for the diagnosis and treatment of acute and chronic heart failure. Eur. Heart J. 42, 3599--3726 (2021). \href{https://doi.org/10.1093/eurheartj/ehab368}{\nolinkurl{doi:10.1093/eurheartj/ehab368}}
\item
  Bai, W. et al. Automated cardiovascular magnetic resonance image analysis with fully convolutional networks. J. Cardiovasc. Magn. Reson. 20, 65 (2018). \href{https://doi.org/10.1186/s12968-018-0471-x}{\nolinkurl{doi:10.1186/s12968-018-0471-x}}
\item
  Campello, V. M. et al. Multi-centre, multi-vendor and multi-disease cardiac segmentation: the M\&Ms challenge. IEEE Trans. Med. Imaging 40, 3543--3554 (2021). \href{https://doi.org/10.1109/TMI.2021.3090082}{\nolinkurl{doi:10.1109/TMI.2021.3090082}}
\item
  Petersen, S. E. et al. UK Biobank's cardiovascular magnetic resonance protocol. J. Cardiovasc. Magn. Reson. 18, 8 (2016). \href{https://doi.org/10.1186/s12968-016-0227-4}{\nolinkurl{doi:10.1186/s12968-016-0227-4}}
\item
  Caron, M. et al. Emerging properties in self-supervised vision transformers. In Proc. IEEE/CVF International Conference on Computer Vision (2021). \href{https://arxiv.org/abs/2104.14294}{arXiv:2104.14294}
\item
  Zhou, J. et al. iBOT: image BERT pre-training with online tokenizer. In International Conference on Learning Representations (2022). \href{https://arxiv.org/abs/2111.07832}{arXiv:2111.07832}
\item
  Oquab, M. et al. DINOv2: learning robust visual features without supervision. Trans. Mach. Learn. Res. (2024). \href{https://arxiv.org/abs/2304.07193}{arXiv:2304.07193}
\item
  Ouyang, D. et al. Video-based AI for beat-to-beat assessment of cardiac function. Nature 580, 252--256 (2020). \href{https://doi.org/10.1038/s41586-020-2145-8}{\nolinkurl{doi:10.1038/s41586-020-2145-8}}
\item
  Christensen, M., Vukadinovic, M., Yuan, N. \& Ouyang, D. Vision--language foundation model for echocardiogram interpretation. Nat. Med. 30, 1481--1488 (2024). \href{https://doi.org/10.1038/s41591-024-02959-y}{\nolinkurl{doi:10.1038/s41591-024-02959-y}}
\item
  Vukadinovic, M. et al. Comprehensive echocardiogram evaluation with view primed vision language AI. Nature 650, 970--977 (2026). \href{https://doi.org/10.1038/s41586-025-09850-x}{\nolinkurl{doi:10.1038/s41586-025-09850-x}}
\item
  Holste, G. et al. Complete AI-enabled echocardiography interpretation with multitask deep learning. JAMA 334, 306--318 (2025). \href{https://doi.org/10.1001/jama.2025.8731}{\nolinkurl{doi:10.1001/jama.2025.8731}}
\item
  Bertasius, G., Wang, H. \& Torresani, L. Is space-time attention all you need for video understanding? In International Conference on Machine Learning (2021). \href{https://arxiv.org/abs/2102.05095}{arXiv:2102.05095}
\item
  Arnab, A. et al. ViViT: a video vision transformer. In Proc. IEEE/CVF International Conference on Computer Vision (2021). \href{https://arxiv.org/abs/2103.15691}{arXiv:2103.15691}
\item
  Tong, Z., Song, Y., Wang, J. \& Wang, L. VideoMAE: masked autoencoders are data-efficient learners for self-supervised video pre-training. In Advances in Neural Information Processing Systems (2022). \href{https://arxiv.org/abs/2203.12602}{arXiv:2203.12602}
\item
  Fu, Y. et al. Development and validation of a versatile foundation model for cine cardiac magnetic resonance image analysis. Commun. Med. 6 (2026). \href{https://doi.org/10.1038/s43856-026-01636-0}{\nolinkurl{doi:10.1038/s43856-026-01636-0}}
\item
  Jacob, A. J. et al. Towards a cardiovascular magnetic resonance foundation model for multi-task cardiac image analysis. J. Cardiovasc. Magn. Reson. 27, 101967 (2025). \href{https://doi.org/10.1016/j.jocmr.2025.101967}{\nolinkurl{doi:10.1016/j.jocmr.2025.101967}}
\item
  Shad, R. et al. A generalizable deep learning system for cardiac MRI. Nat. Biomed. Eng. (2026). \href{https://doi.org/10.1038/s41551-026-01637-3}{\nolinkurl{doi:10.1038/s41551-026-01637-3}}
\item
  Zhang, Y. et al. Whole heart 3D+T representation learning through sparse 2D cardiac MR images. In Medical Image Computing and Computer Assisted Intervention -- MICCAI 2024 (2024). \href{https://doi.org/10.1007/978-3-031-72378-0_34}{\nolinkurl{doi:10.1007/978-3-031-72378-0_34}}
\item
  Zhang, Y. et al. Towards cardiac MRI foundation models: comprehensive visual-tabular representations for whole-heart assessment and beyond. Med. Image Anal. 103756 (2025). \href{https://doi.org/10.1016/j.media.2025.103756}{\nolinkurl{doi:10.1016/j.media.2025.103756}}
\item
  Bernard, O. et al. Deep learning techniques for automatic MRI cardiac multi-structures segmentation and diagnosis: is the problem solved? IEEE Trans. Med. Imaging 37, 2514--2525 (2018). \href{https://doi.org/10.1109/TMI.2018.2837502}{\nolinkurl{doi:10.1109/TMI.2018.2837502}}
\item
  Wang, Z. et al. Enabling ultra-fast cardiovascular imaging across heterogeneous clinical environments with a generalist foundation model and multimodal database. Preprint at \href{https://arxiv.org/abs/2512.21652}{arXiv:2512.21652} (2025). \href{https://doi.org/10.48550/arXiv.2512.21652}{\nolinkurl{doi:10.48550/arXiv.2512.21652}}
\item
  Qayyum, A. et al. Foundation model for whole-heart segmentation: leveraging student-teacher learning in multi-modal medical imaging. Preprint at \href{https://arxiv.org/abs/2503.19005}{arXiv:2503.19005} (2025). \href{https://doi.org/10.48550/arXiv.2503.19005}{\nolinkurl{doi:10.48550/arXiv.2503.19005}}
\end{enumerate}

\clearpage
\section*{Supplementary information}

\subsection*{Supplementary Figures}

\begin{figure}[!htbp]
\centering
\includegraphics[width=\linewidth,height=0.72\textheight,keepaspectratio]{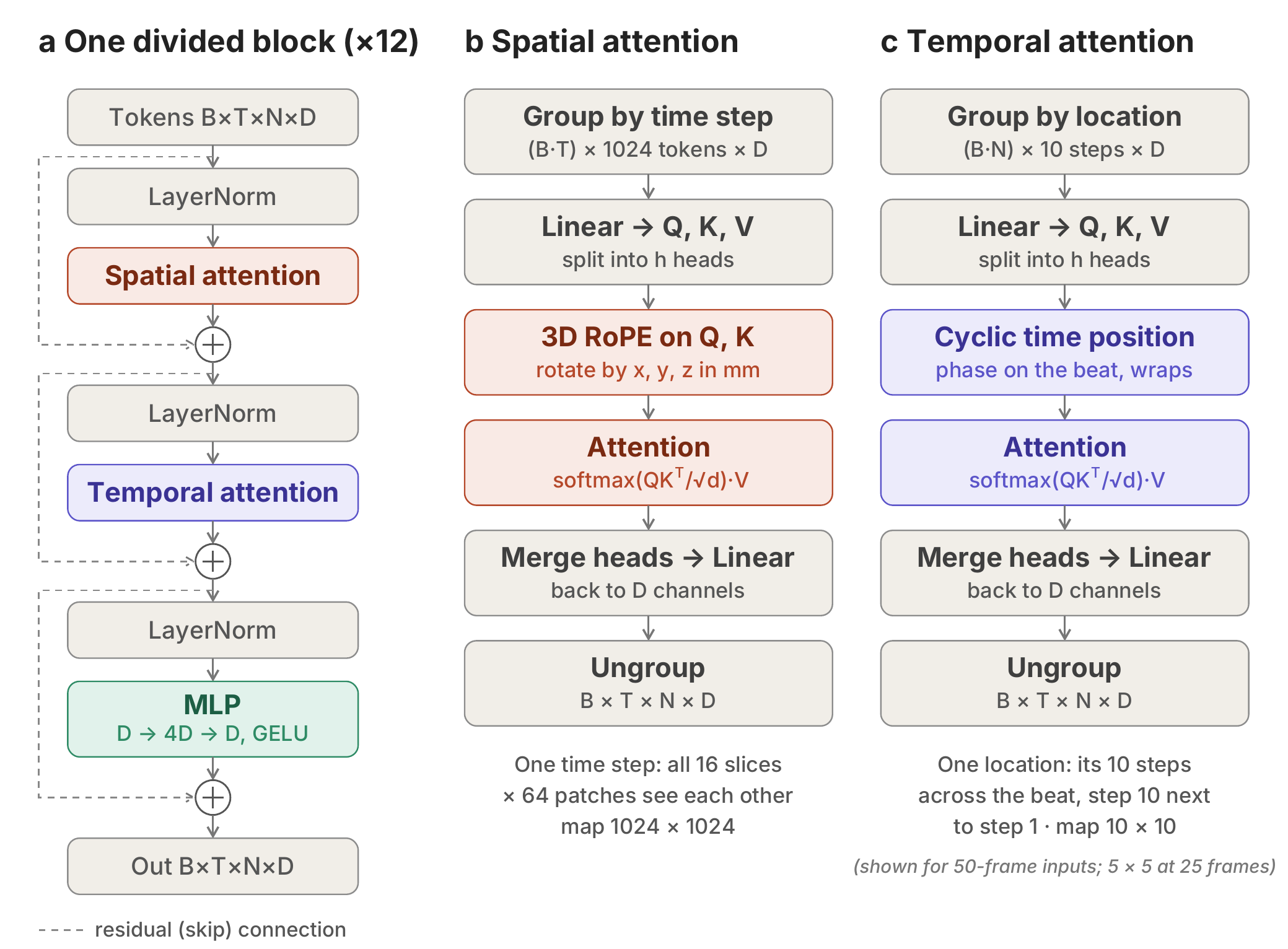}
\caption*{\textbf{Supplementary Fig. 1 \textbar{} One backbone for all five encoders, differing only in temporal attention.} The short-axis cine stack is cut into tubelets of 5 frames × 1 slice × 16 × 16 pixels (1 × 1 × 16 × 16 for Late-ViT-S and 3D-ViT-S) and embedded by a convolutional stem with rotary position encoding in millimetres (space) and over the cardiac phase (time). Twelve blocks apply spatial attention, then temporal attention, then an MLP. Pretraining uses a student and an exponential-moving-average teacher with a DINO head on the class token, an iBOT head on masked patch tokens and a KoLeo term; fine-tuning uses a linear classification or regression head. Token counts are shown for 50-frame inputs (16 slices × 64 patches = 1,024 spatial tokens; 10 time steps); at 25 frames (MMCMR, ACDC) the temporal attention map is 5 × 5. Details in Supplementary Note 1.}
\end{figure}

\begin{figure}[!htbp]
\centering
\includegraphics[width=\linewidth,height=0.72\textheight,keepaspectratio]{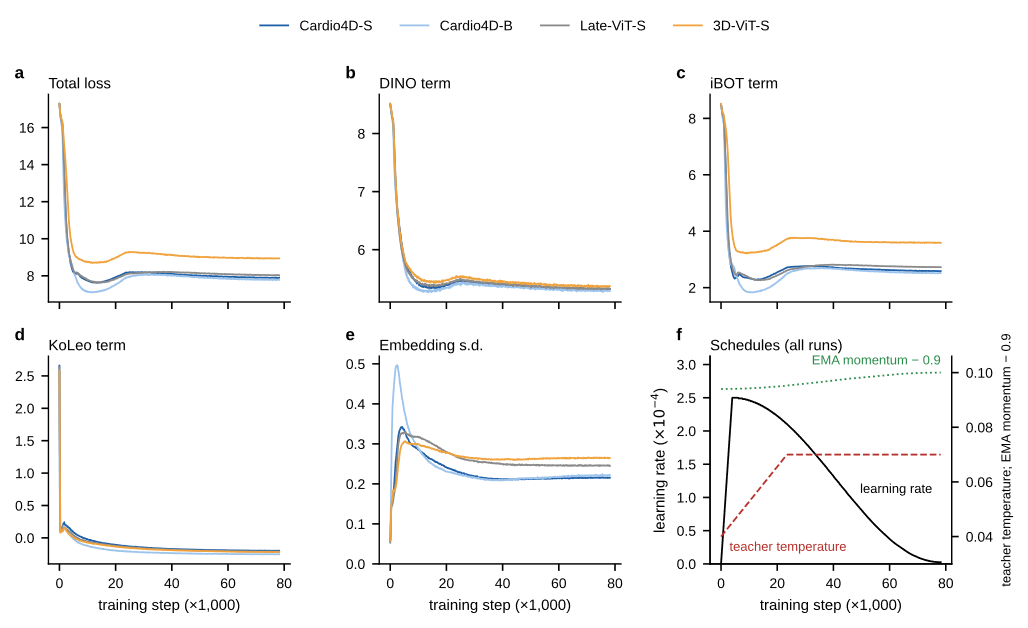}
\caption*{\textbf{Supplementary Fig. 2 \textbar{} All four encoders pretrain stably; masked patches are hardest to predict for the single-frame encoder.} Logged every 100 of 78,200 steps for the four pretrained encoders (rows repeated after job resumes removed; no smoothing). \textbf{a}, Total loss = DINO + iBOT + 0.1 × KoLeo. \textbf{b--d}, Its terms; the KoLeo term is negative once embeddings spread out. \textbf{e}, Standard deviation of the embedding, which would fall towards zero under collapse. \textbf{f}, Schedules common to all runs: learning rate (warm-up over 4,000 steps, cosine decay to 2.5 × 10⁻⁶), teacher temperature (0.04 → 0.07 over 30\% of training) and teacher momentum (0.994 → 1).}
\end{figure}

\begin{figure}[!htbp]
\centering
\includegraphics[width=\linewidth,height=0.72\textheight,keepaspectratio]{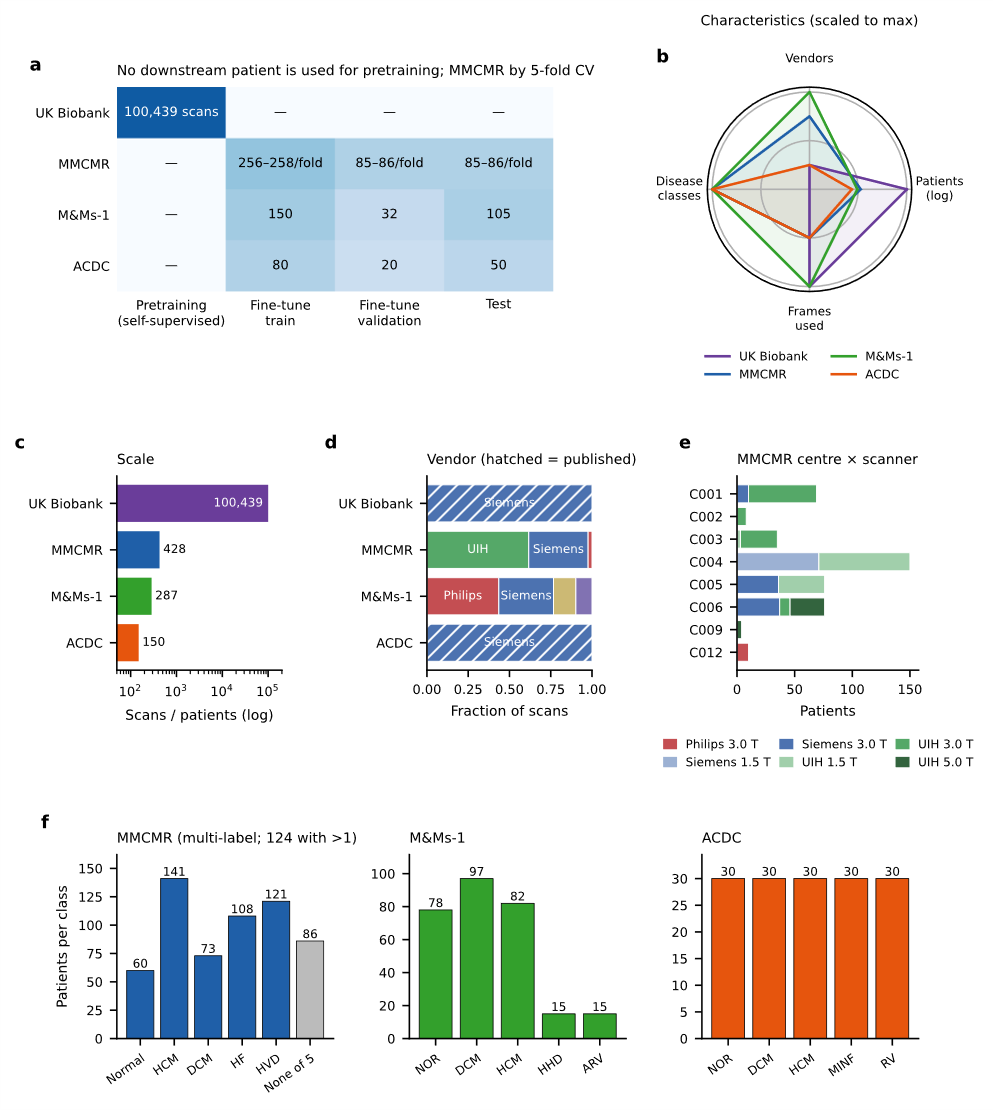}
\caption*{\textbf{Supplementary Fig. 3 \textbar{} Pretraining and evaluation data never share a patient, and the test data add centres, vendors and field strengths.} \textbf{a}, Data use. UK Biobank (100,439 scans from 95,509 participants) is used only for self-supervised pretraining; no downstream patient is seen during pretraining. M\&Ms-1 and ACDC use fixed train/validation/test splits (three seeds); MMCMR (428 patients) uses 5-fold cross-validation, so every patient is tested once. \textbf{b}, Dataset characteristics, each axis scaled to its maximum across datasets. \textbf{c}, Dataset size (log scale). \textbf{d}, Scanner vendor per dataset; hatched bars are taken from the dataset publications (UK Biobank, ACDC) because vendor is not recorded per patient. \textbf{e}, MMCMR patients per centre by vendor and field strength (1.5, 3.0 and 5.0 T). \textbf{f}, Patients per diagnostic class. MMCMR is multi-label (124 patients carry more than one label); 86 carry none of the five target labels and are negatives for all labels. Each cine is resampled in time to a fixed number of frames (UK Biobank and M\&Ms-1 50, MMCMR and ACDC 25) by interpolation over the closed cardiac cycle, in pretraining and fine-tuning alike.}
\end{figure}

\begin{figure}[!htbp]
\centering
\includegraphics[width=\linewidth,height=0.72\textheight,keepaspectratio]{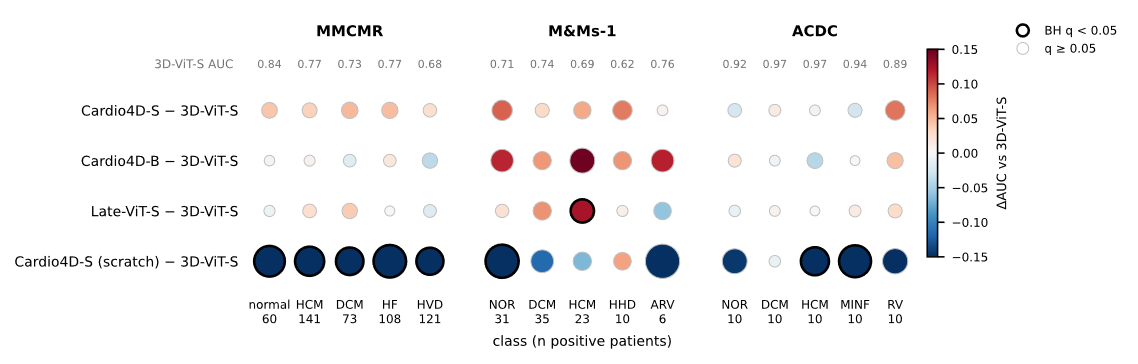}
\caption*{\textbf{Supplementary Fig. 4 \textbar{} Cardio4D-S has a higher AUC than 3D-ViT-S in 12 of 15 classes, none significant on its own.} One-vs-rest AUC per class; MMCMR out-of-fold over five folds, M\&Ms-1 and ACDC test sets with class probabilities averaged over three seeds. Colour and size, AUC difference to 3D-ViT-S (colour scale clipped at ±0.15); dark outline, Benjamini--Hochberg q \textless{} 0.05 across the 15 classes within each model (paired bootstrap over patients, 10,000 resamples). Grey numbers, 3D-ViT-S AUC; numbers under the classes, positive patients. Secondary analysis.}
\end{figure}

\begin{figure}[!htbp]
\centering
\includegraphics[width=\linewidth,height=0.72\textheight,keepaspectratio]{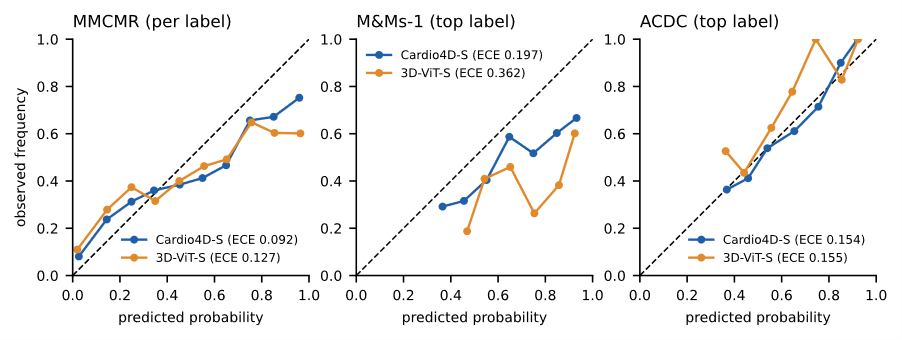}
\caption*{\textbf{Supplementary Fig. 5 \textbar{} Cardio4D-S is better calibrated than 3D-ViT-S on MMCMR and M\&Ms-1.} Reliability diagrams of Cardio4D-S and 3D-ViT-S: observed frequency against predicted probability within bins of predicted probability (empty bins omitted); dashed line, perfect calibration. MMCMR, every label of every patient (out-of-fold, n = 428); M\&Ms-1 (n = 105) and ACDC (n = 50), probability of the predicted class. Expected calibration error (ECE) is given in each legend. Brier score differences (Cardio4D-S − 3D-ViT-S; paired bootstrap, exploratory, unadjusted): MMCMR −0.020 (−0.030 to −0.011), M\&Ms-1 −0.136 (−0.238 to −0.032), ACDC −0.004 (−0.107 to 0.097). The diagrams use 10 equal-width bins of the seed-averaged probabilities; ECE uses 15 equal-width bins, averaged over labels for MMCMR and given as the mean over three seeds for M\&Ms-1 and ACDC.}
\end{figure}

\begin{figure}[!htbp]
\centering
\includegraphics[width=\linewidth,height=0.72\textheight,keepaspectratio]{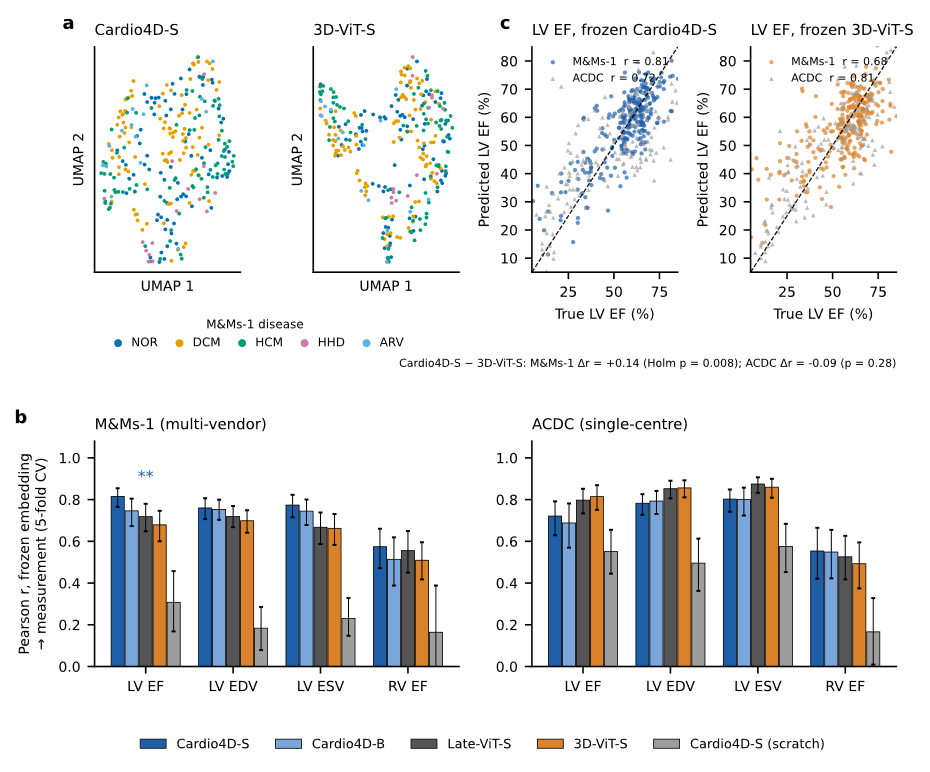}
\caption*{\textbf{Supplementary Fig. 6 \textbar{} Frozen Cardio4D-S embeddings predict LVEF on M\&Ms-1 better than 3D-ViT-S embeddings.} All embeddings are frozen (no fine-tuning). \textbf{a}, UMAP of frozen M\&Ms-1 embeddings from Cardio4D-S and 3D-ViT-S, coloured by diagnosis. \textbf{b}, Pearson correlation between measured and predicted LV EF, LV end-diastolic volume, LV end-systolic volume and RV EF, from ridge regression on standardised embeddings with out-of-fold predictions from 5-fold cross-validation (M\&Ms-1, n = 286; ACDC, n = 150); error bars, 95\% CI; ** Holm-adjusted P \textless{} 0.01 for Cardio4D-S against 3D-ViT-S (paired bootstrap over patients, Holm across the eight tests). \textbf{c}, Out-of-fold LV EF predictions against true LV EF for Cardio4D-S and 3D-ViT-S on M\&Ms-1 (circles) and ACDC (triangles); dashed line, identity. Cardio4D-S minus 3D-ViT-S: M\&Ms-1 Δr = +0.14 (Holm P = 0.008); ACDC Δr = −0.09 (P = 0.28).}
\end{figure}

\begin{figure}[!htbp]
\centering
\includegraphics[width=\linewidth,height=0.72\textheight,keepaspectratio]{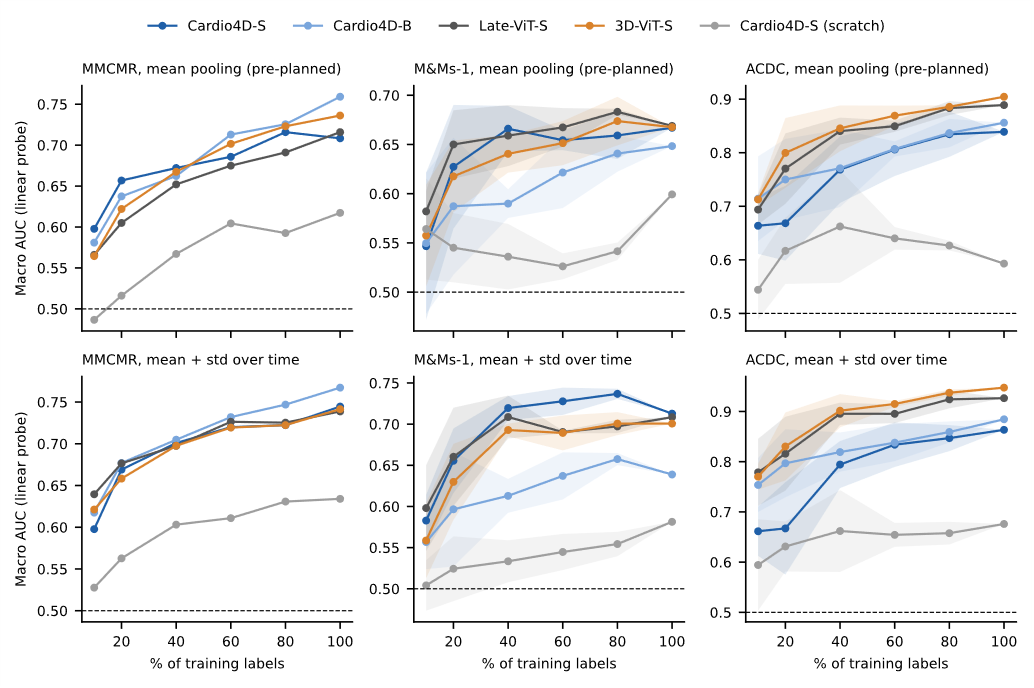}
\caption*{\textbf{Supplementary Fig. 7 \textbar{} With frozen embeddings and a linear classifier, no encoder is consistently best.} Macro AUC of a linear classifier on frozen embeddings against the percentage of training labels (10--100\%), for the five encoders. Top row, embeddings mean-pooled over tokens and time (pre-planned); bottom row, mean and standard deviation over time concatenated. MMCMR, one out-of-fold estimate over five folds (no band); M\&Ms-1 and ACDC, mean over three seeds, shaded band ±1 s.d. over seeds. Dashed line, chance.}
\end{figure}

\begin{figure}[!htbp]
\centering
\includegraphics[width=\linewidth,height=0.72\textheight,keepaspectratio]{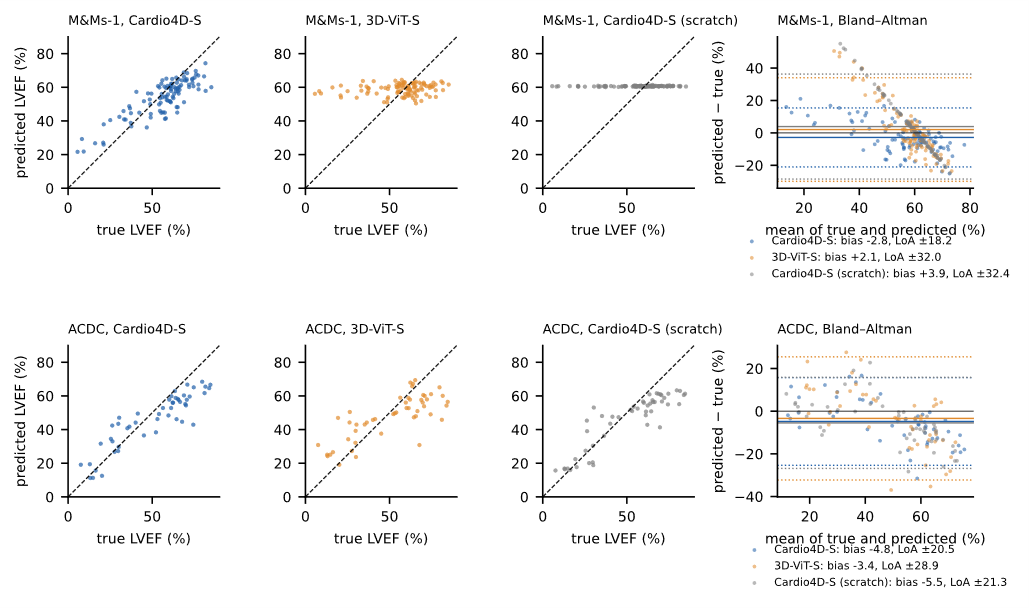}
\caption*{\textbf{Supplementary Fig. 8 \textbar{} On M\&Ms-1 only the motion-aware encoder's LVEF predictions follow the true values.} Predicted against true LVEF for Cardio4D-S, 3D-ViT-S and Cardio4D-S (scratch) on the M\&Ms-1 (n = 105) and ACDC (n = 50) test sets, with Bland--Altman plots (solid line, bias; dotted lines, 95\% limits of agreement). Points are predictions averaged over three fine-tuning seeds (best-validation checkpoint); targets from expert contours. MAE, Pearson r and paired tests are in Table 3 and the Results.}
\end{figure}

\begin{figure}[!htbp]
\centering
\includegraphics[width=\linewidth,height=0.72\textheight,keepaspectratio]{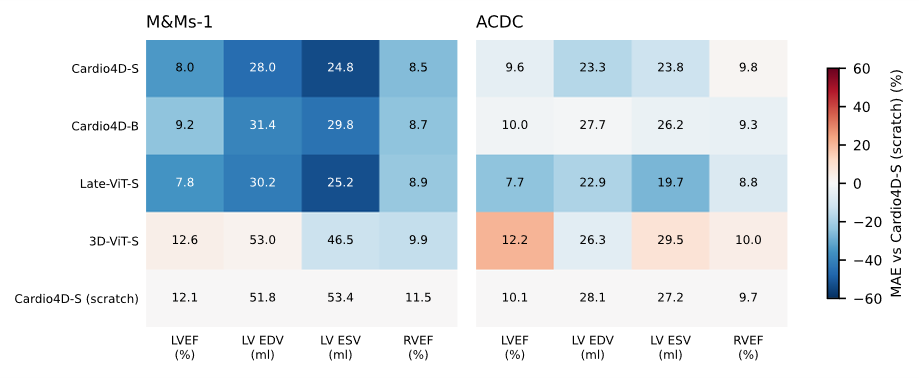}
\caption*{\textbf{Supplementary Fig. 9 \textbar{} A motion-aware encoder has the lowest error for every} \textbf{regression target.} MAE (numbers) of LVEF, LV end-diastolic volume, LV end-systolic volume and RVEF for each encoder (mean over three seeds, best-validation checkpoint); colour, percentage difference from Cardio4D-S (scratch) (blue, lower error).}
\end{figure}

\begin{figure}[!htbp]
\centering
\includegraphics[width=\linewidth,height=0.72\textheight,keepaspectratio]{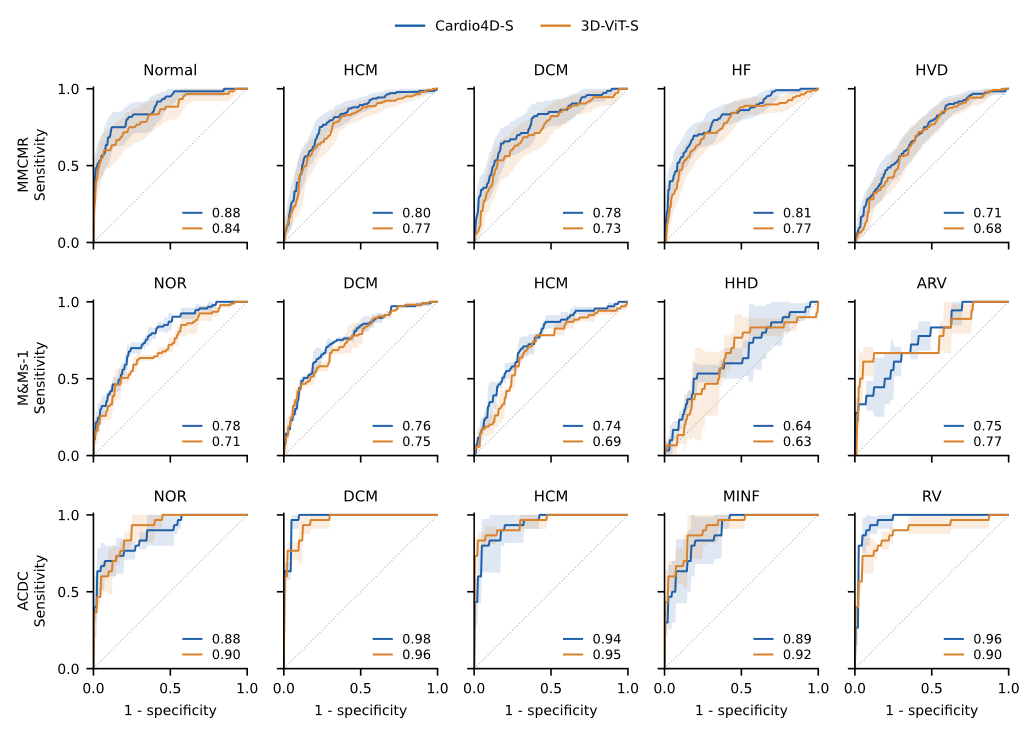}
\caption*{\textbf{Supplementary Fig. 10 \textbar{} On MMCMR the Cardio4D-S ROC curve lies on or above that of 3D-ViT-S for every label.} One-vs-rest ROC curves of Cardio4D-S and 3D-ViT-S for each class: MMCMR (top; out-of-fold, n = 428), M\&Ms-1 (middle; n = 105) and ACDC (bottom; n = 50). Numbers, AUC. For M\&Ms-1 and ACDC, curves and AUCs are means over three seeds, averaged on a common false-positive-rate grid, with shaded bands of ±1 s.d. over seeds; these per-seed means differ by up to 0.06 from Supplementary Fig. 4, which uses seed-averaged probabilities. Dotted line, chance.}
\end{figure}

\begin{figure}[!htbp]
\centering
\includegraphics[width=\linewidth,height=0.72\textheight,keepaspectratio]{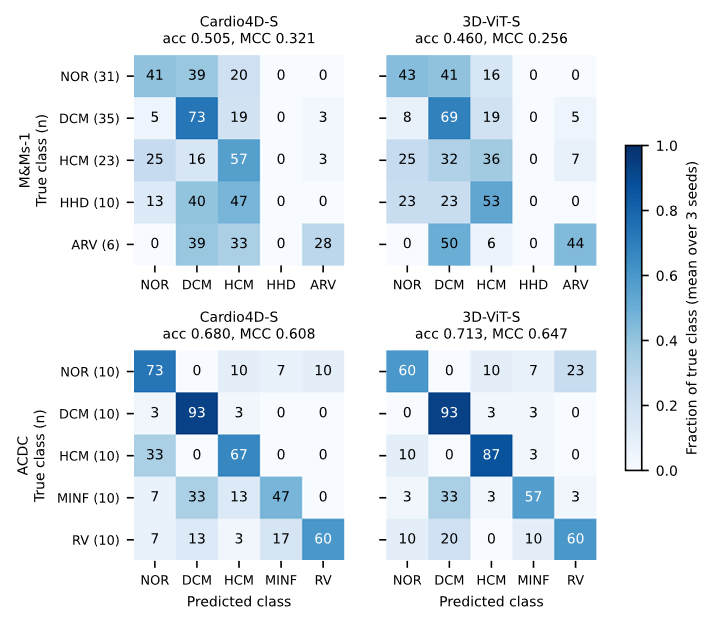}
\caption*{\textbf{Supplementary Fig. 11 \textbar{} Confusion matrices: Cardio4D-S recognises HCM more often on M\&Ms-1, 3D-ViT-S on ACDC.} Confusion matrices of Cardio4D-S and 3D-ViT-S on M\&Ms-1 (top) and ACDC (bottom). Numbers and shading, percentage of each true class assigned to each predicted class, averaged over three seeds; patients per true class in brackets. Accuracy and MCC above each matrix. Neither model predicted hypertensive heart disease (HHD) on M\&Ms-1.}
\end{figure}

\begin{figure}[!htbp]
\centering
\includegraphics[width=\linewidth,height=0.72\textheight,keepaspectratio]{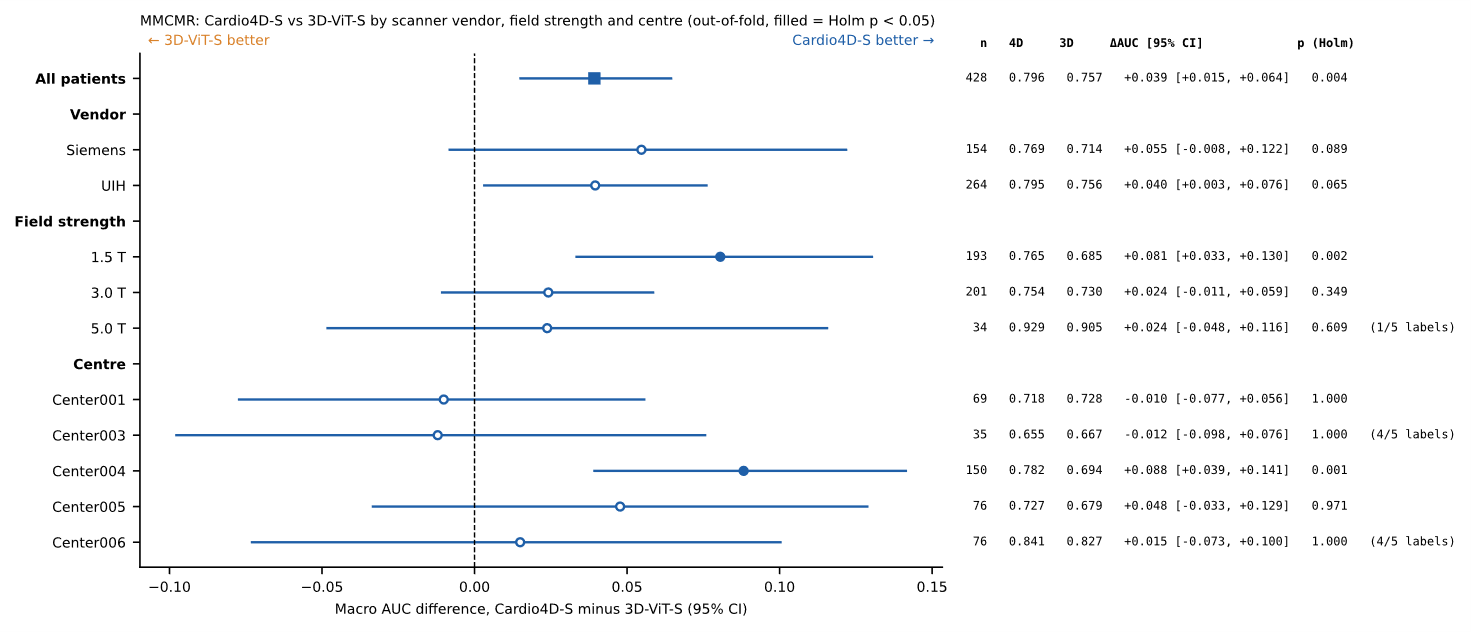}
\caption*{\textbf{Supplementary Fig. 12 \textbar{} The MMCMR gain is not driven by a single site, vendor or field strength.} Difference in out-of-fold macro AUC on MMCMR (Cardio4D-S minus 3D-ViT-S), with 95\% paired-bootstrap CIs, within subgroups by scanner vendor, field strength and centre. P values are Holm-adjusted within each grouping (vendor, field strength, centre); the all-patients row is the pre-specified primary comparison (Table 2; Holm P = 0.0036). Filled markers, adjusted P \textless{} 0.05; open markers, not significant. Right, n and each model's macro AUC. Where only some of the five labels have both positive and negative patients in a subgroup, the AUC is averaged over those labels (noted in brackets). Secondary analysis. Subgroups of 10 or fewer patients are not shown (Philips, n = 10; centres 002, 009 and 012, n = 8, 4 and 10). At 5.0 T only one label has both positive and negative patients.}
\end{figure}

\begin{figure}[!htbp]
\centering
\includegraphics[width=\linewidth,height=0.72\textheight,keepaspectratio]{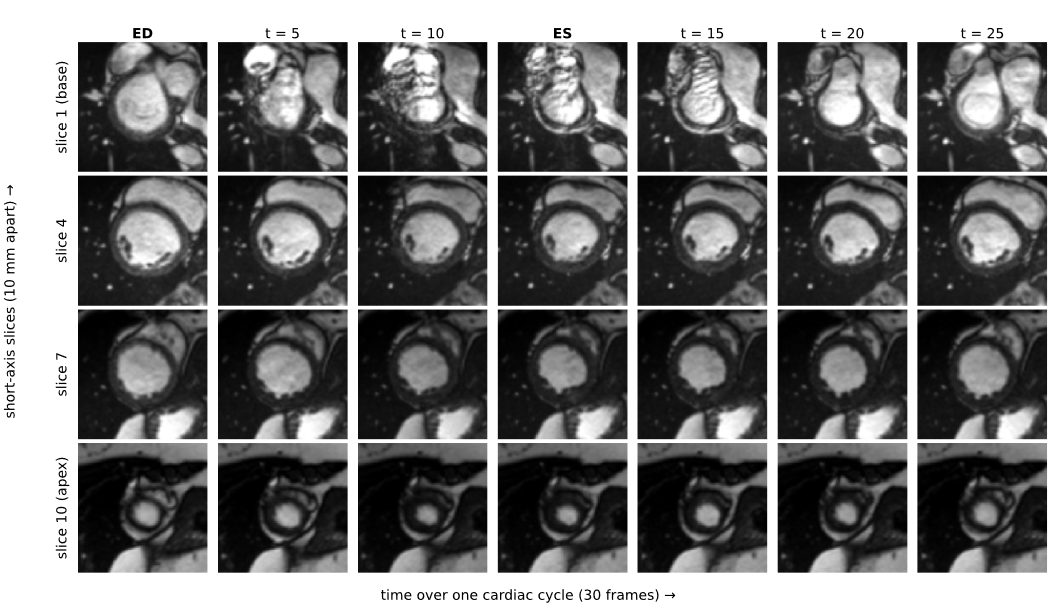}
\caption*{\textbf{Supplementary Fig. 13 \textbar{} A 4D input shows the ventricles filling and emptying at every slice level.} Short-axis cine of ACDC test patient 101: slices 1 (base), 4, 7 and 10 (apex), 10 mm apart, at end-diastole (ED), end-systole (ES) and frames 5, 10, 15, 20 and 25 of the 30 acquired frames. Every slice and frame together form one 4D input; before training, each cine is resampled to 25 frames over the cycle (Methods).}
\end{figure}

\begin{figure}[!htbp]
\centering
\includegraphics[width=\linewidth,height=0.72\textheight,keepaspectratio]{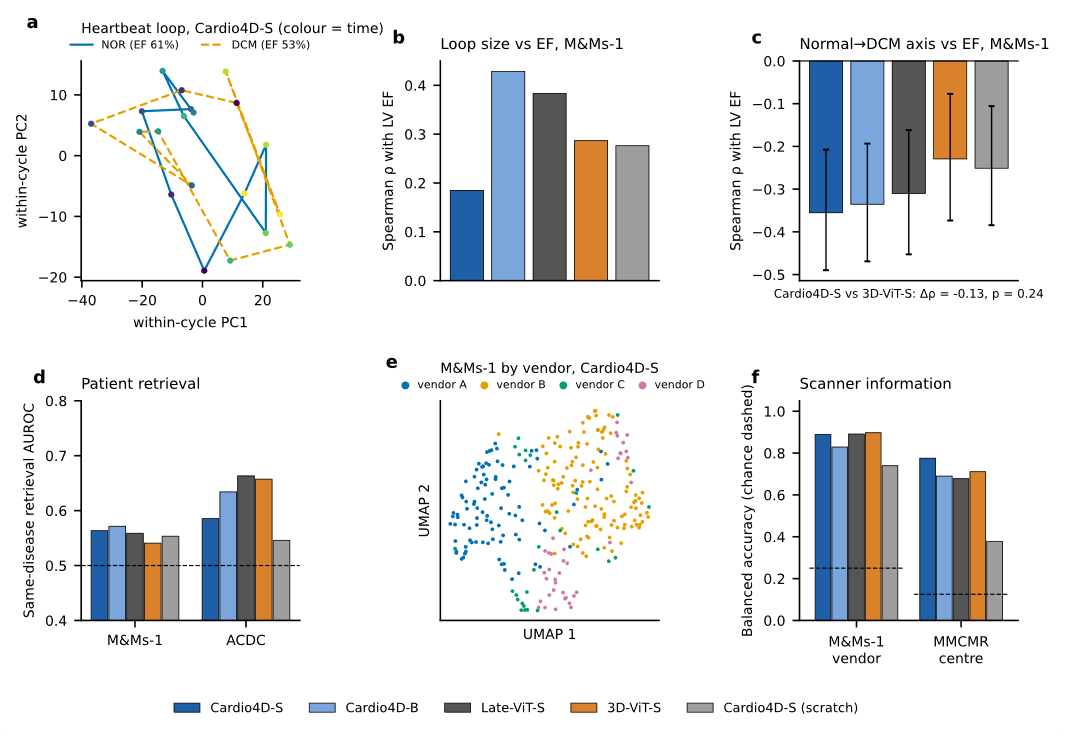}
\caption*{\textbf{Supplementary Fig. 14 \textbar{} Frozen embeddings trace the cardiac cycle and also carry scanner and centre information.} All embeddings are frozen (no fine-tuning). \textbf{a}, Path of the Cardio4D-S embedding over one cardiac cycle, projected on the first two within-cycle principal components, for one normal (EF 61\%) and one DCM (EF 53\%) M\&Ms-1 patient, each the patient with the median EF of their class; colour, time. The components are fitted to the per-frame embeddings of all M\&Ms-1 patients after subtracting each patient's mean over the cycle. \textbf{b}, Spearman correlation between loop size (mean distance of the per-frame embeddings from the patient's mean over the cycle) and LV EF on M\&Ms-1 (n = 286), per encoder. \textbf{c}, Spearman correlation between each patient's position on the normal-to-DCM axis of the embedding space and LV EF on M\&Ms-1 (n = 174); error bars, 95\% CI; Cardio4D-S vs 3D-ViT-S Δρ = −0.13, P = 0.24. \textbf{d}, Same-disease retrieval: AUROC for ranking patients of the same class above others by embedding similarity; dashed line, chance. \textbf{e}, UMAP of M\&Ms-1 Cardio4D-S embeddings coloured by scanner vendor (A--D). \textbf{f}, Balanced accuracy of a linear classifier predicting M\&Ms-1 vendor and MMCMR centre from the embeddings; dashed lines, chance.}
\end{figure}

\subsection*{Supplementary Note 1: model architecture}

Supplementary Fig. 1 shows, left to right:

\begin{enumerate}
\def\labelenumi{\arabic{enumi}.}
\item
  Input: a short-axis stack of S slices × T frames after cyclic resampling.
\item
  Tokenisation: space--time patches, convolutional stem with the tubelet\textquotesingle s frames as channels, rotary position encoding in millimetres (space) and over the cardiac phase (time); tubelets of 5 frames × 1 slice × 16 × 16 pixels (1 × 1 × 16 × 16 for Late-ViT-S and 3D-ViT-S).
\item
  Encoder: 12 blocks of divided attention (space, then time, then MLP), width 384 (ViT-S) or 768 (ViT-B).
\item
  Variants beside it: Late-ViT-S (spatial blocks per frame, temporal fusion after the last block) and 3D-ViT-S (single frame in pretraining).
\item
  Pretraining heads: student and EMA teacher, DINO head on the class token, iBOT head on masked patch tokens, KoLeo on class embeddings.
\item
  Fine-tuning heads: linear classifier (softmax or per-label sigmoid) and linear regressor for LVEF, LV EDV, LV ESV and RVEF.
\end{enumerate}

Supplementary Table 1 lists parameters per encoder, token counts and input sizes.

\textbf{Supplementary Table 1 \textbar{} Encoder architectures.} All encoders use 12 blocks, voxel spacing 10 × 1.5 × 1.5 mm and gradient checkpointing.

\begin{longtable}[]{@{}
  >{\raggedright\arraybackslash}p{(\columnwidth - 10\tabcolsep) * \real{0.1983}}
  >{\raggedright\arraybackslash}p{(\columnwidth - 10\tabcolsep) * \real{0.1667}}
  >{\raggedright\arraybackslash}p{(\columnwidth - 10\tabcolsep) * \real{0.1667}}
  >{\raggedright\arraybackslash}p{(\columnwidth - 10\tabcolsep) * \real{0.1667}}
  >{\raggedright\arraybackslash}p{(\columnwidth - 10\tabcolsep) * \real{0.1667}}
  >{\raggedright\arraybackslash}p{(\columnwidth - 10\tabcolsep) * \real{0.1350}}@{}}
\toprule\noalign{}
\begin{minipage}[b]{\linewidth}\raggedright
Setting
\end{minipage} & \begin{minipage}[b]{\linewidth}\raggedright
Cardio4D-S
\end{minipage} & \begin{minipage}[b]{\linewidth}\raggedright
Cardio4D-B
\end{minipage} & \begin{minipage}[b]{\linewidth}\raggedright
Late-ViT-S
\end{minipage} & \begin{minipage}[b]{\linewidth}\raggedright
3D-ViT-S
\end{minipage} & \begin{minipage}[b]{\linewidth}\raggedright
Cardio4D-S (scratch)
\end{minipage} \\
\midrule\noalign{}
\endhead
\bottomrule\noalign{}
\endlastfoot
Width / heads & 384 / 6 & 768 / 12 & 384 / 6 & 384 / 6 & 384 / 6 \\
Patch (frames × slices × pixels) & 5 × 1 × 16 × 16 & 5 × 1 × 16 × 16 & 1 × 1 × 16 × 16 & 1 × 1 × 16 × 16 & 5 × 1 × 16 × 16 \\
Attention & divided time--space & divided time--space & spatial per frame, then 4 temporal blocks & spatial only & divided time--space \\
Frames per pretraining clip & 50 & 50 & 10 & 1 & --- \\
Pretraining config & ssl\_\allowbreak{}dino4d\_\allowbreak{}div\_\allowbreak{}100ep & ssl\_\allowbreak{}dino4d\_\allowbreak{}div\_\allowbreak{}b\_\allowbreak{}100ep & ssl\_\allowbreak{}dino4d\_\allowbreak{}late\_\allowbreak{}100ep & ssl\_\allowbreak{}dino3d\_\allowbreak{}true\_\allowbreak{}100ep & none \\
Encoder parameters (M) & 28.7 & 114.2 & 28.9 & 21.6 & 28.7 \\
\end{longtable}

\subsection*{Supplementary Note 2: pretraining, training and validation}

All encoders were pretrained on the same 100,439 scans for 100 epochs (782 steps per epoch, 78,200 steps) with a global batch of 128 (32 studies per GPU on one four-GPU node; Cardio4D-B 16 per GPU on two nodes); Late-ViT-S saw 10-frame clips and 3D-ViT-S single frames, as chains of 24-hour jobs on NVIDIA GH200 nodes that resumed from the last full checkpoint. Pretraining has no labelled validation set, so it was monitored by:

\begin{itemize}
\item
  the total loss and its DINO, iBOT and KoLeo components every 100 steps;
\item
  the standard deviation of the normalised embeddings, to detect collapse to a constant;
\item
  gradient norm and peak memory.
\end{itemize}

The checkpoint after the final step was used for every encoder; no checkpoint was selected on downstream data. Supplementary Fig. 2 plots these curves for all four pretrained encoders, and Supplementary Table 3 lists every hyperparameter and Supplementary Table 4 the compute.

All four runs trained stably (Supplementary Fig. 2). The embedding s.d. rose from about 0.05 to between 0.21 and 0.27 and stayed there, so no run collapsed. Each loss fell steeply in the first few thousand steps, dipped, and rose slightly while the teacher temperature was still increasing, before settling. At step 78,200 the DINO term was almost the same for every encoder (5.29--5.37), but the iBOT term was clearly higher for 3D-ViT-S (3.59) than for Cardio4D-S (2.59), Cardio4D-B (2.52) and Late-ViT-S (2.72): masked patch tokens are harder to predict without the other cardiac phases (Supplementary Table 2).

\textbf{Supplementary Table 2 \textbar{} Pretraining losses at the final step (78,200).} Values at the last logged step for the four pretrained encoders; embedding s.d., standard deviation of the normalised embeddings.

\begin{longtable}[]{@{}
  >{\raggedright\arraybackslash}p{(\columnwidth - 10\tabcolsep) * \real{0.2008}}
  >{\raggedright\arraybackslash}p{(\columnwidth - 10\tabcolsep) * \real{0.1845}}
  >{\raggedright\arraybackslash}p{(\columnwidth - 10\tabcolsep) * \real{0.1114}}
  >{\raggedright\arraybackslash}p{(\columnwidth - 10\tabcolsep) * \real{0.1114}}
  >{\raggedright\arraybackslash}p{(\columnwidth - 10\tabcolsep) * \real{0.1282}}
  >{\raggedright\arraybackslash}p{(\columnwidth - 10\tabcolsep) * \real{0.2637}}@{}}
\toprule\noalign{}
\begin{minipage}[b]{\linewidth}\raggedright
Encoder
\end{minipage} & \begin{minipage}[b]{\linewidth}\raggedright
Total loss
\end{minipage} & \begin{minipage}[b]{\linewidth}\raggedright
DINO
\end{minipage} & \begin{minipage}[b]{\linewidth}\raggedright
iBOT
\end{minipage} & \begin{minipage}[b]{\linewidth}\raggedright
KoLeo
\end{minipage} & \begin{minipage}[b]{\linewidth}\raggedright
Embedding s.d.
\end{minipage} \\
\midrule\noalign{}
\endhead
\bottomrule\noalign{}
\endlastfoot
Cardio4D-S & 7.90 & 5.33 & 2.59 & −0.20 & 0.215 \\
Cardio4D-B & 7.78 & 5.29 & 2.52 & −0.25 & 0.222 \\
Late-ViT-S & 8.03 & 5.33 & 2.72 & −0.21 & 0.245 \\
3D-ViT-S & 8.94 & 5.37 & 3.59 & −0.22 & 0.265 \\
\end{longtable}

\textbf{Supplementary Table 3 \textbar{} Pretraining hyperparameters.} Identical for all four pretrained encoders unless noted.

\begin{longtable}[]{@{}
  >{\raggedright\arraybackslash}p{(\columnwidth - 4\tabcolsep) * \real{0.1697}}
  >{\raggedright\arraybackslash}p{(\columnwidth - 4\tabcolsep) * \real{0.3314}}
  >{\raggedright\arraybackslash}p{(\columnwidth - 4\tabcolsep) * \real{0.4989}}@{}}
\toprule\noalign{}
\begin{minipage}[b]{\linewidth}\raggedright
Group
\end{minipage} & \begin{minipage}[b]{\linewidth}\raggedright
Setting
\end{minipage} & \begin{minipage}[b]{\linewidth}\raggedright
Value
\end{minipage} \\
\midrule\noalign{}
\endhead
\bottomrule\noalign{}
\endlastfoot
Data & Scans / participants & 100,439 / 95,509 UK Biobank short-axis cine \\
Data & Frames per clip & 50 (Late-ViT-S 10; 3D-ViT-S 1) \\
Optimisation & Steps & 78,200 (about 100 epochs) \\
Optimisation & Batch per GPU & 32 on 4 GPUs (Cardio4D-B: 16 on 2 nodes); global 128 \\
Optimisation & Peak learning rate, warm-up & AdamW (β = 0.9, 0.95); 2.5 × 10⁻⁴ after 4,000 warm-up steps, then cosine decay to 2.5 × 10⁻⁶ \\
Optimisation & Weight decay, gradient clipping & 0.05, 3.0 \\
Optimisation & Seed & 0 \\
Views & Global views & 2, covering 75--100\% of the 192 mm field of view, resampled to 128 × 128 px \\
Views & Local views & 4, covering 30--50\% of the field of view, resampled to 64 × 64 px \\
Views & Rotation & up to ±15° \\
Heads & DINO / iBOT prototypes & 4,096 / 4,096 \\
Heads & Head MLP hidden / bottleneck & 2,048 / 256 \\
Heads & Last layer frozen & first 1,000 steps \\
Distillation & Student temperature $\tau_s$ & 0.1 \\
Distillation & Teacher temperature $\tau_t$ & 0.04 → 0.07 over the first 30\% \\
Distillation & Teacher momentum m & 0.994 → 1.0 \\
Masking & Studies masked & 50\% \\
Masking & Ratio per masked study & U(0.10, 0.50), motion-weighted tubes \\
Loss & $\lambda_{\mathrm{iBOT}}$, $\lambda_{\mathrm{KoLeo}}$ & 1.0, 0.1 \\
Checkpoints & Resume, encoder & every 1,000, every 5,000 steps \\
\end{longtable}

\textbf{Supplementary Table 4 \textbar{} Pretraining compute.} Node-hours summed over each job chain from the scheduler; one node holds four GH200 GPUs.

\begin{longtable}[]{@{}
  >{\raggedright\arraybackslash}p{(\columnwidth - 4\tabcolsep) * \real{0.3427}}
  >{\raggedright\arraybackslash}p{(\columnwidth - 4\tabcolsep) * \real{0.3337}}
  >{\raggedright\arraybackslash}p{(\columnwidth - 4\tabcolsep) * \real{0.3236}}@{}}
\toprule\noalign{}
\begin{minipage}[b]{\linewidth}\raggedright
Encoder
\end{minipage} & \begin{minipage}[b]{\linewidth}\raggedright
Node-hours
\end{minipage} & \begin{minipage}[b]{\linewidth}\raggedright
GPU-hours
\end{minipage} \\
\midrule\noalign{}
\endhead
\bottomrule\noalign{}
\endlastfoot
Cardio4D-S & 89.4 & 358 \\
Cardio4D-B & 179.5 & 718 \\
Late-ViT-S & 49.8 & 199 \\
3D-ViT-S & 8.2 & 33 \\
Total & 326.9 & 1,308 \\
\end{longtable}

All self-distillation runs together, pilots and ablations included, used 729.9 node-hours.

\subsection*{Supplementary Note 3: fine-tuning, training and validation}

For each dataset, the training, validation and test patients are fixed and shared by every model and both tasks (classification and regression test patients matched one to one). Per run:

\begin{enumerate}
\def\labelenumi{\arabic{enumi}.}
\item
  Train on the training patients, evaluate on the validation patients after every epoch.
\item
  Keep the checkpoint with the best validation score (MCC for M\&Ms-1 and ACDC classification, macro AUC for MMCMR, LVEF MAE for regression).
\item
  Evaluate that checkpoint once on the test patients and store the per-patient predictions.
\end{enumerate}

MMCMR uses five folds with one seed, and AUC is computed on the pooled out-of-fold predictions of all 428 patients. M\&Ms-1 and ACDC use a fixed test set with three seeds. All reported numbers are recomputed from these stored predictions by one script; training logs are never used for reported results. Supplementary Table 5 lists the fine-tuning hyperparameters.

\textbf{Supplementary Table 5 \textbar{} Fine-tuning hyperparameters.}

\begin{longtable}[]{@{}
  >{\raggedright\arraybackslash}p{(\columnwidth - 6\tabcolsep) * \real{0.3817}}
  >{\raggedright\arraybackslash}p{(\columnwidth - 6\tabcolsep) * \real{0.2134}}
  >{\raggedright\arraybackslash}p{(\columnwidth - 6\tabcolsep) * \real{0.2055}}
  >{\raggedright\arraybackslash}p{(\columnwidth - 6\tabcolsep) * \real{0.1995}}@{}}
\toprule\noalign{}
\begin{minipage}[b]{\linewidth}\raggedright
Setting
\end{minipage} & \begin{minipage}[b]{\linewidth}\raggedright
M\&Ms-1
\end{minipage} & \begin{minipage}[b]{\linewidth}\raggedright
ACDC
\end{minipage} & \begin{minipage}[b]{\linewidth}\raggedright
MMCMR
\end{minipage} \\
\midrule\noalign{}
\endhead
\bottomrule\noalign{}
\endlastfoot
Frames used & 50 & 25 & 25 \\
Task head & 5-class softmax & 5-class softmax & 5-label sigmoid \\
Selection metric (classification) & MCC & MCC & macro AUC \\
Selection metric (regression) & MAE & MAE & --- \\
Splits and seeds & fixed test, seeds 0--2 & fixed test, seeds 0--2 & 5 folds, seed 0 \\
\end{longtable}

\begin{longtable}[]{@{}
  >{\raggedright\arraybackslash}p{(\columnwidth - 2\tabcolsep) * \real{0.4962}}
  >{\raggedright\arraybackslash}p{(\columnwidth - 2\tabcolsep) * \real{0.5038}}@{}}
\toprule\noalign{}
\begin{minipage}[b]{\linewidth}\raggedright
Setting
\end{minipage} & \begin{minipage}[b]{\linewidth}\raggedright
Value
\end{minipage} \\
\midrule\noalign{}
\endhead
\bottomrule\noalign{}
\endlastfoot
Learning rate η, minimum & AdamW, 1 × 10⁻⁴, cosine to 1 × 10⁻⁶ per iteration \\
Layer decay δ & 0.75 (Cardio4D-S (scratch): none) \\
Epochs, warm-up, early-stopping patience & 150, 10, 60 \\
Batch size & 4 \\
Weight decay, gradient clipping & 0.05, 1.0 \\
Stochastic depth, head dropout & 0.1, 0.3 \\
Label smoothing & 0.1 \\
Weight EMA decay & 0.998 \\
Precision & bfloat16 \\
Class weights, balanced sampling & none, no \\
Spatial augmentation (p = 0.8) & rotation ±180°, scale ±15\%, translation ±8\% \\
Intensity augmentation (p = 0.8) & brightness ±0.2, contrast ±0.2 \\
Noise (p = 0.3) & Gaussian, s.d. 0.1 \\
Temporal shift & up to 1 frame \\
Regression loss and targets & MSE on LVEF, LV EDV, LV ESV, RVEF \\
\end{longtable}

\subsection*{Supplementary Note 4: supplementary encoders}

Supplementary Table 6 reports encoders outside the main comparison: Cardio4D-B after 19,550 steps, Cardio4D-S after 40,000 steps, a Cardio4D-S (no motion) control and ViTa as an external reference. They are not part of any primary or Holm-adjusted comparison.

\textbf{Supplementary Table 6a \textbar{} Encoders outside the main comparison.} Cardio4D-S is shown for reference. Same fine-tuning protocol, splits and test sets as Table 2.

\begin{longtable}[]{@{}
  >{\raggedright\arraybackslash}p{(\columnwidth - 10\tabcolsep) * \real{0.2306}}
  >{\raggedright\arraybackslash}p{(\columnwidth - 10\tabcolsep) * \real{0.1245}}
  >{\raggedright\arraybackslash}p{(\columnwidth - 10\tabcolsep) * \real{0.1628}}
  >{\raggedright\arraybackslash}p{(\columnwidth - 10\tabcolsep) * \real{0.1635}}
  >{\raggedright\arraybackslash}p{(\columnwidth - 10\tabcolsep) * \real{0.1590}}
  >{\raggedright\arraybackslash}p{(\columnwidth - 10\tabcolsep) * \real{0.1597}}@{}}
\toprule\noalign{}
\begin{minipage}[b]{\linewidth}\raggedright
Encoder
\end{minipage} & \begin{minipage}[b]{\linewidth}\raggedright
MMCMR AUCᵃ
\end{minipage} & \begin{minipage}[b]{\linewidth}\raggedright
M\&Ms-1 AUCᵇ
\end{minipage} & \begin{minipage}[b]{\linewidth}\raggedright
M\&Ms-1 MCCᵇ
\end{minipage} & \begin{minipage}[b]{\linewidth}\raggedright
ACDC AUCᵇ
\end{minipage} & \begin{minipage}[b]{\linewidth}\raggedright
ACDC MCCᵇ
\end{minipage} \\
\midrule\noalign{}
\endhead
\bottomrule\noalign{}
\endlastfoot
Cardio4D-S (reference) & 0.796 & 0.737 ± 0.009 & 0.321 ± 0.015 & 0.930 ± 0.034 & 0.608 ± 0.071 \\
Cardio4D-S, 40,000 steps & 0.797 & 0.752 ± 0.007 & 0.337 ± 0.073 & 0.938 ± 0.006 & 0.627 ± 0.064 \\
Cardio4D-B, 19,550 steps & 0.776 & 0.749 ± 0.015 & 0.351 ± 0.026 & 0.948 ± 0.017 & 0.726 ± 0.018 \\
Cardio4D-S (no motion) & 0.765 & 0.698 ± 0.025 & 0.239 ± 0.048 & 0.924 ± 0.038 & 0.658 ± 0.065 \\
ViTa (external reference) & 0.782 & 0.781 ± 0.007 & 0.385 ± 0.036 & 0.942 ± 0.023 & 0.721 ± 0.050 \\
\end{longtable}

ᵃ Out-of-fold macro AUC, n = 428. ᵇ Mean ± s.d. over three seeds; n = 105 (M\&Ms-1) and 50 (ACDC). ViTa differs in architecture, pretraining data and number of frames, so it is not a controlled comparison.

\textbf{Supplementary Table 6b \textbar{} Paired tests of the no-motion control.} Differences A − B with 95\% paired-bootstrap CIs over test patients (10,000 resamples), two-sided P values, Holm-adjusted within each dataset and metric.

\begin{longtable}[]{@{}
  >{\raggedright\arraybackslash}p{(\columnwidth - 10\tabcolsep) * \real{0.1245}}
  >{\raggedright\arraybackslash}p{(\columnwidth - 10\tabcolsep) * \real{0.2809}}
  >{\raggedright\arraybackslash}p{(\columnwidth - 10\tabcolsep) * \real{0.0979}}
  >{\raggedright\arraybackslash}p{(\columnwidth - 10\tabcolsep) * \real{0.3018}}
  >{\raggedright\arraybackslash}p{(\columnwidth - 10\tabcolsep) * \real{0.0845}}
  >{\raggedright\arraybackslash}p{(\columnwidth - 10\tabcolsep) * \real{0.1104}}@{}}
\toprule\noalign{}
\begin{minipage}[b]{\linewidth}\raggedright
Dataset
\end{minipage} & \begin{minipage}[b]{\linewidth}\raggedright
A − B
\end{minipage} & \begin{minipage}[b]{\linewidth}\raggedright
Metric
\end{minipage} & \begin{minipage}[b]{\linewidth}\raggedright
Difference (95\% CI)
\end{minipage} & \begin{minipage}[b]{\linewidth}\raggedright
P
\end{minipage} & \begin{minipage}[b]{\linewidth}\raggedright
Holm P
\end{minipage} \\
\midrule\noalign{}
\endhead
\bottomrule\noalign{}
\endlastfoot
MMCMR & Cardio4D-S − no motion & AUC & \textbf{+0.031} (0.009 to 0.053) & 0.005 & \textbf{0.011} \\
MMCMR & No motion − 3D-ViT-S & AUC & +0.008 (−0.014 to 0.032) & 0.47 & 0.47 \\
M\&Ms-1 & Cardio4D-S − no motion & AUC & +0.042 (−0.019 to 0.104) & 0.17 & 0.34 \\
M\&Ms-1 & Cardio4D-S − no motion & MCC & +0.103 (−0.022 to 0.231) & 0.10 & 0.21 \\
M\&Ms-1 & No motion − 3D-ViT-S & AUC & +0.009 (−0.047 to 0.065) & 0.75 & 0.75 \\
M\&Ms-1 & No motion − 3D-ViT-S & MCC & −0.074 (−0.179 to 0.031) & 0.16 & 0.21 \\
ACDC & Cardio4D-S − no motion & AUC & +0.002 (−0.043 to 0.048) & 0.92 & 1.00 \\
ACDC & Cardio4D-S − no motion & MCC & −0.027 (−0.155 to 0.098) & 0.67 & 1.00 \\
ACDC & No motion − 3D-ViT-S & AUC & +0.005 (−0.041 to 0.052) & 0.84 & 1.00 \\
ACDC & No motion − 3D-ViT-S & MCC & +0.026 (−0.098 to 0.150) & 0.67 & 1.00 \\
\end{longtable}

Bold, Holm-adjusted P \textless{} 0.05. For M\&Ms-1 and ACDC the bootstrap uses each patient's class probabilities averaged over three seeds.

\end{document}